\documentclass[10pt,twocolumn,letterpaper]{article}

\usepackage[pagenumbers]{cvpr} % To force page numbers, e.g. for an arXiv version

\usepackage[dvipsnames]{xcolor}
\usepackage{amsmath}
\usepackage{amssymb}
\usepackage{booktabs}
\usepackage{graphicx}

\definecolor{cvprblue}{rgb}{0.21,0.49,0.74}
\usepackage[pagebackref,breaklinks,colorlinks,allcolors=cvprblue]{hyperref}

\def\confName{CVPR}
\def\confYear{2027}

\title{LoopEdit: Towards Training-free Looped Image Editing}

\author{
Kairan Zhang$^{1,*}$, \quad
Zeyu Wang $^{2,*}$, \quad
Xinyu Wang $^{3}$, \quad
Chao Liu $^{3}$, \quad
Mark Fong $^{2}$, \quad
Yinhan Zhang$^{2,\dagger}$ \\
\\
$^{1}$ City University of Hong Kong \quad
$^{2}$ HKUST \quad
$^{3}$ Tsinghua University
\\
\\
Project Page: \href{https://yinhan-zhang.github.io/loopedit}{https://yinhan-zhang.github.io/loopedit}
}

\begin{document}

% Page-1 full-width title + Figure 1 (Teaser), matching CVPR27_LoopHR layout
\twocolumn[{%
\renewcommand\twocolumn[1][]{#1}%
\maketitle

\begin{center}
    \centering
    \vspace{-2em}
    \captionsetup{type=figure}
    \includegraphics[width=\textwidth]{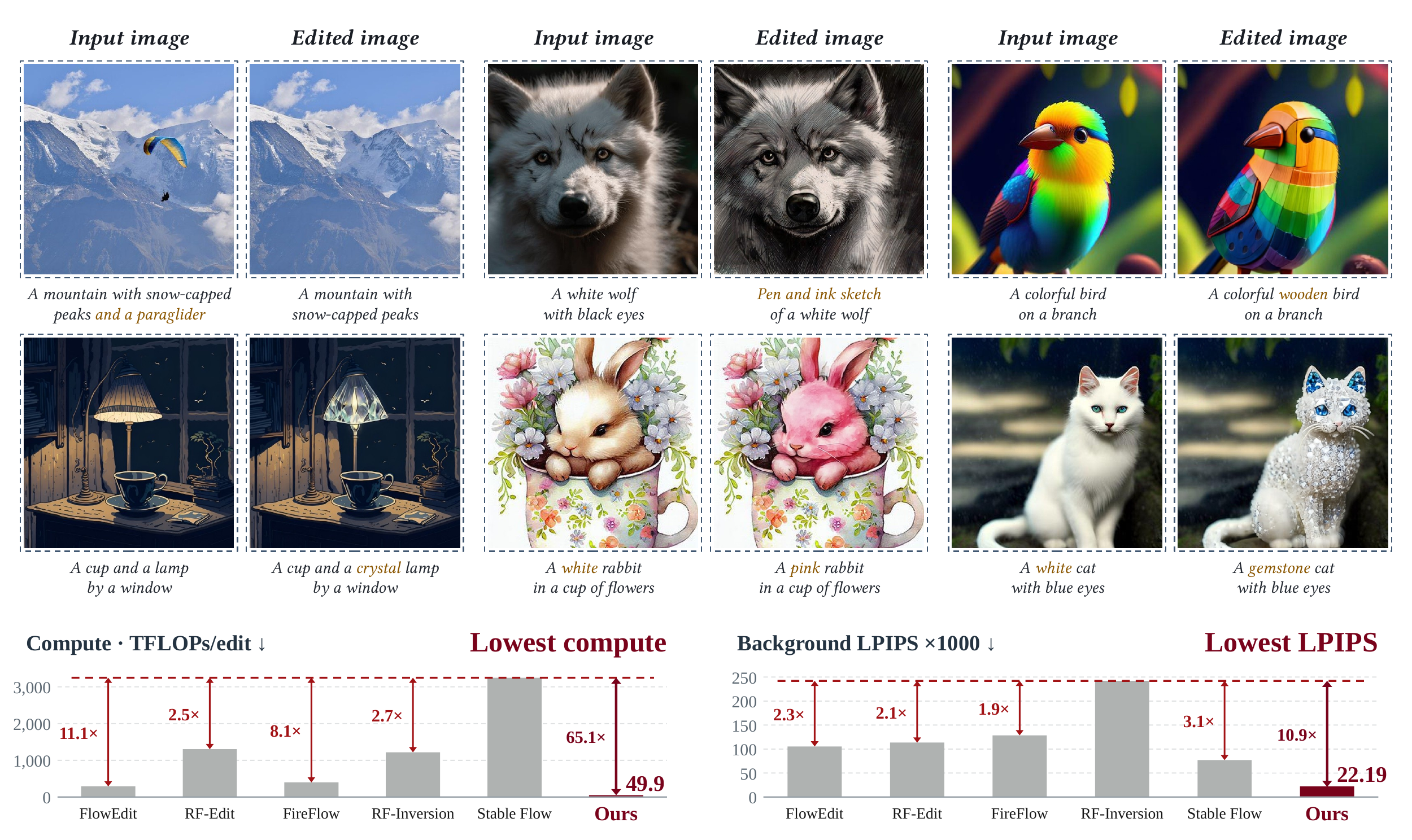}
    \caption{\textbf{Results of LoopEdit.} Training-free editing results on a frozen Looped-DiT without inversion or external segmentors. \textbf{Top:} qualitative editing results with preserved backgrounds and lighting. \textbf{Bottom:} compute (TFLOPs/edit at $20\times 2$) and PIE-Bench background LPIPS ($\times 10^3$ at $50\times 4$) against five baselines.}
    \label{fig:teaser}
\end{center}%
}]

\newcommand\blfootnote[1]{%
  \begingroup
  \renewcommand\thefootnote{}\footnote{#1}%
  \addtocounter{footnote}{-1}%
  \endgroup
}

\blfootnote{$*$ Equal contribution.}
\blfootnote{$\dagger$ Corresponding author.}

\begin{abstract}
We present LoopEdit, a training-free image editing framework built on a pixel-space looped diffusion transformer. 
LoopEdit replaces external spatial constraints and output-level corrections with inversion-free residual control inside the recurrent denoiser. Specifically, \emph{intrinsic scope localization} identifies coherent editable regions from early hidden states, avoiding rigid masks and resolving mask locking. \emph{Subspace residual projection} confines visual updates to the editable region while keeping text conditioning unrestricted, preventing intra-pass leakage. \emph{Damped trajectory contraction} combines difference-gated guidance with adaptive source-residual suppression to prevent cross-step background drift and source ghosting.
On PIE-Bench, LoopEdit outperforms 2B--12B baselines in both background preservation and CLIP alignment, ranking first on six of seven standard metrics with only 4.4 GiB of memory.
\end{abstract}

\begin{figure}[t]
    \centering
    \includegraphics[width=\columnwidth]{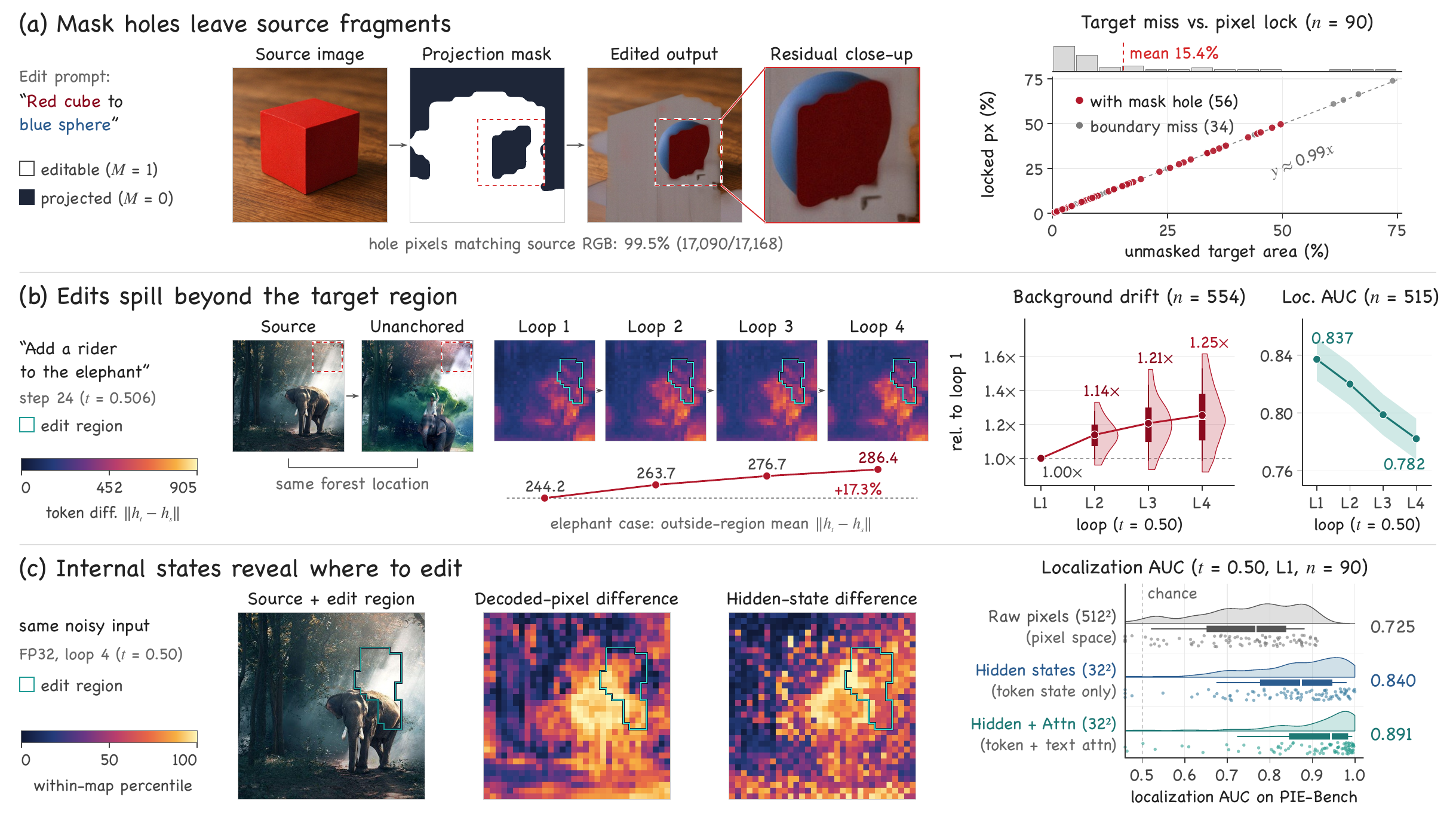}
    \caption{\textbf{Motivation of our work.} (a) Pixel-projection masks leave enclosed holes that lock missed target pixels to the source (15.4\% of the target area on average). (b) Unanchored loops spread edits outside the target region (drift 1.25×) while localizing the edit less accurately. (c) Loop 1 hidden state differences localize edits far better than decoded-pixel differences, and changed-word attention sharpens them further.
    }
    \label{fig:motivation}
\end{figure}

\section{Introduction}
\label{sec:intro}

Training-free text-guided image editing modifies objects, attributes, or styles in a real image given only a source--target caption pair, with neither paired training data nor per-image fine-tuning. Flow and diffusion backbones~\cite{lipman2023flow, liu2023rectified, peebles2023dit, esser2024sd3, stability2024sd35, bfl2024flux} have made this setting practical, and both interactive creation and post-production require the same thing from an edit: it must take effect completely where requested, and leave unrelated regions and lighting untouched.

Existing editors all decide \emph{where} to edit at a point where the information needed to decide is already mixed—at the output, or at the level of a single step. Mask-projection methods make that decision binary, from external segmentation or vision-language models~\cite{kirillov2023sam, ravi2025sam2, yang2026directedit, susladkar2026rewardflow} or from thresholded prediction differences~\cite{couairon2023diffedit, gong2025instantedit}; a binary decision is wrong wherever it is wrong, segmentors add model and memory overhead, and hard clipping rules out global stylization. Flow-inversion methods re-noise the source and re-denoise it under the target prompt on large latent backbones~\cite{rout2025rfinversion, wang2025rfsolver, deng2025fireflow, xu2025ftedit, avrahami2025stableflow, jiao2026unieditflow}; this roughly doubles inference steps, demands multi-billion-parameter memory, and still under-delivers the edit while the background drifts. Inversion-free transport methods couple source and target trajectories directly~\cite{kulikov2025flowedit, yoon2025splitflow, beaudouin2026dvrf}, but still need heavy latent backbones and act only between steps, so a strong edit moves background structure.

As shown in Fig.~\ref{fig:motivation}, we measure what this costs on a frozen pixel-space looped denoiser, and the costs are concrete. \emph{(i) Mask locking}: in 56 of 90 edits the projection mask contains enclosed holes, whose pixels are copied from the source verbatim (99.5\%), locking 15.4\% of the target area on average (Fig.~\ref{fig:motivation}a). \emph{(ii) Intra-pass leakage}: within a single step, the token distance outside the edit region grows from 244.2 at loop 1 to 286.4 at loop 4 ($+17.3\%$) and background drift reaches $1.25\times$ (Fig.~\ref{fig:motivation}b). \emph{(iii) Loss of selectivity}: over the same loops, localization AUC falls from 0.837 to 0.782; the states that end up doing the editing are the ones that least know where the edit belongs. The three compound rather than add: holes lock 15.4\% of the target to the source, what remains has to absorb the whole edit, and what is written there leaks outside the region and accumulates in later loops. This raises the question: can a frozen compact pixel-space model both locate and confine an edit, using quantities it computes itself, without inversion or external segmentors?

Looped diffusion transformers expose exactly such quantities. A feed-forward DiT decodes once, at its last layer, so control is confined to step-level outputs.  Looped-DiT~\cite{chng2026looped}, a compact frozen pixel-space model without a VAE~\cite{li2026jit}, instead iterates a weight-shared core $B$ for $K$ loops per step and decodes every intermediate state $h^{(r)}$, $r=1,\dots,K$, to clean RGB through one shared decoder $C$. Because deep supervision aligns every exit with the same clean target, the cross-branch difference $e^{(r)} = h_{t,\text{img}}^{(r)} - h_{s,\text{img}}^{(r)}$ at each loop is itself a residual that $C$ maps to a meaningful RGB difference: the residual is decodable, not noise. At the first loop it already locates the edit better than the difference of two decoded pixels, 0.840 versus 0.725 localization AUC, from $32\times32$ tokens against $512\times512$ pixels, and changed word attention sharpens it to 0.891 (Fig.~\ref{fig:motivation}c). 
Two properties make it the right handle: it exists before decoding, and it is sharpest at the first loop, before later loops degrade its selectivity from 0.837 to 0.782. Attention- and feature-manipulation editors~\cite{hertz2023p2p, cao2023masactrl} also act inside a network, but they steer a single feed-forward pass and expose no such residual.

We propose \textbf{LoopEdit}, a training-free framework that edits a Looped-DiT on its own internal residual axis. 
\textbf{(1) Intrinsic scope localization} replaces the binary mask that locks 15.4\% of the target to the source: the editable region is read from loop-1 residuals as a coherent token-level scope paired with continuous spatial evidence, with no segmentor and no pixel-level clipping. 
\textbf{(2) Subspace residual projection} blocks the leak where it is written: visual state updates are projected onto that scope while text conditioning stays unrestricted, so the prompt still reaches every token, but no edit can be written outside the scope, and since this happens before decoding, leakage never reaches RGB. 
\textbf{(3) Damped trajectory contraction} cancels what accumulates: guidance is gated by the source--target prompt difference and damped late in sampling, while source residuals inside the edited region are adaptively suppressed, so off-region residuals contract toward zero across steps, erased source contours cannot re-emerge, and identical prompts reproduce the input exactly. None of the three adds parameters, inversion, or external models; all act on states the frozen backbone already computes.

On PIE-Bench~\cite{ju2024direct}, LoopEdit ranks first on six of the seven standard metrics, outperforming editors up to $46\times$ larger. Against the strongest 258M baseline, it reduces background LPIPS by 69.6\% while also improving CLIP alignment, at 4.4 GiB peak inference memory (Fig.~\ref{fig:teaser}).
Our contributions are summarized as follows:
 \begin{itemize}
    \item We present \textbf{LoopEdit}, a training-free image editing framework that exploits recurrent states of Looped-DiT for internal residual control without inversion or external segmentors.
    
    \item We introduce residual-subspace control, replacing rigid pixel-level constraints with adaptive control inside the network. The editable region is read from loop-1 residuals, not a binary mask. Visual updates are projected onto that token subspace, preventing intra-pass leakage. Residual trajectories are contracted, suppressing cross-step drift and source ghosting.

    \item On PIE-Bench, LoopEdit obtains SOTA on six of seven metrics, reducing background LPIPS by 69.6\% on the same backbone while outperforming 2B--12B editors in both background preservation and CLIP alignment.
\end{itemize}
\section{Related Work}
\label{sec:related}

\subsection{Flow-based Image Editing}
Training-free diffusion or rectified-flow editing~\cite{lipman2023flow, liu2023rectified, esser2024sd3, bfl2024flux} follows two main routes. Inversion-based editors map real images back to noise before conditional denoising via prompt optimization, edit-friendly noise, higher-order solvers, or trajectory alignment~\cite{song2021ddim, dhariwal2021diffusion, mokady2023nulltext, huberman2024editfriendly, ju2024direct, rout2025rfinversion, wang2025rfsolver, deng2025fireflow, xu2025ftedit, avrahami2025stableflow, jiao2026unieditflow, yang2026directedit}, roughly doubling inference cost on large latent backbones. Inversion-free editors bypass inversion via distilled flows or regularized velocity transport~\cite{xu2024infedit, gong2025instantedit, kulikov2025flowedit, kim2026flowalign, yoon2025splitflow, beaudouin2026dvrf, xie2025dnaedit, chi2025kalman, tang2026wssc}. Yet both families intervene only between denoising steps, leaving intra-pass leakage to compound into cross-step accumulation. In contrast, LoopEdit regulates residuals inside recurrent denoiser passes without backward inversion.

\subsection{Localized Editing Control}
Spatial-masking editors protect backgrounds via external vision-language segmentors~\cite{kirillov2023sam, ravi2025sam2, yang2026directedit, susladkar2026rewardflow} or masks from attention, features, or output differences~\cite{hertz2023p2p, couairon2023diffedit, kim2025reflex, gong2025instantedit, long2026followyourshape, jeong2026prismedit}, adding model overhead while risking mask locking on missed local parts or global edits. Feature-injection methods instead copy attention keys, values, or activations across fixed UNet or MMDiT layers~\cite{cao2023masactrl, tumanyan2023pnp, avrahami2025stableflow, zhu2025kvedit, shen2025qkedit, qin2026spotedit, shan2026tedit, zhirnov2026layerverse, yin2026colorctrl, chen2026synps}, requiring offline layer search or user masks. Unlike them, LoopEdit needs neither external segmentors, hard output masks, nor offline layer search.

\subsection{Looped Diffusion Transformer}
Diffusion transformers~\cite{peebles2023dit} have largely superseded UNets, while pixel-space variants~\cite{li2026jit} drop the VAE to map image patches directly to tokens, avoiding autoencoder error with one-to-one patch correspondence. Trained on the linear flow $z(t) = t x + (1 - t)\varepsilon$ without explicit timestep embeddings, Looped-DiT~\cite{chng2026looped} passes image-text tokens from a pre-loop encoder $A$ through $K$ iterations of a weight-shared joint-attention core $B$ into a shared clean-RGB decoder $C$. Deep supervision across all $K$ exits aligns adjacent loop states in one representation space, though prior work uses this architecture solely for text-to-image synthesis. We instead adapt a frozen Looped-DiT directly to training-free real-image editing.

\section{Method}
\label{sec:method}

% problem definition
Given a source image $x_{\text{src}} \in \mathbb{R}^{H \times W \times 3}$ and a source-target prompt pair $(c_s,c_t)$, we aim to generate an edited image $x_{\text{edit}}$ using a frozen Looped-DiT~\cite{chng2026looped}, without training, backward inversion, or external segmentors.
We formulate editing as transporting a clean-space residual $\delta_i$ ($\delta_0=0$) from $t_{\text{start}}$ to $1$ along coupled noisy states:
\[
z_{s,i}=t_i x_{\text{src}}+(1-t_i)\varepsilon_i,\qquad
z_{t,i}=z_{s,i}+\delta_i,
\]
where $\varepsilon_i\sim\mathcal{N}(0,\sigma_\varepsilon^2 I)$ is shared by both trajectories~\cite{kulikov2025flowedit, beaudouin2026dvrf}. Given guided clean predictions $\bar{P}_s$ and $\bar{P}_t$ under $c_s$ and $c_t$, respectively~\cite{ho2022cfg}, we define $\Delta_i=\bar{P}_t-\bar{P}_s$ and update:
\begin{equation}
\delta_{i+1}=\delta_i+\alpha_i(\Delta_i-\delta_i),\qquad
\alpha_i=\frac{t_{i+1}-t_i}{\max(1-t_i,\epsilon_t)},
\label{eq:delta_update}
\end{equation}
where $\epsilon_t$ is a small numerical constant. After $N$ Euler steps, we obtain $x_{\text{edit}}=x_{\text{src}}+\delta_N$.

% overview 
Sec.~\ref{sec:probe} infers the global-versus-local editing scope from early hidden states and identifies coherent editable token regions. Sec.~\ref{sec:anchor} confines visual state updates to the editable region while keeping text conditioning unrestricted, preventing intra-pass leakage. Sec.~\ref{sec:cfg} combines difference-gated guidance with adaptive source-residual suppression to prevent cross-step background drift and source ghosting.

\begin{figure*}[t]
    \centering
    \includegraphics[width=\textwidth]{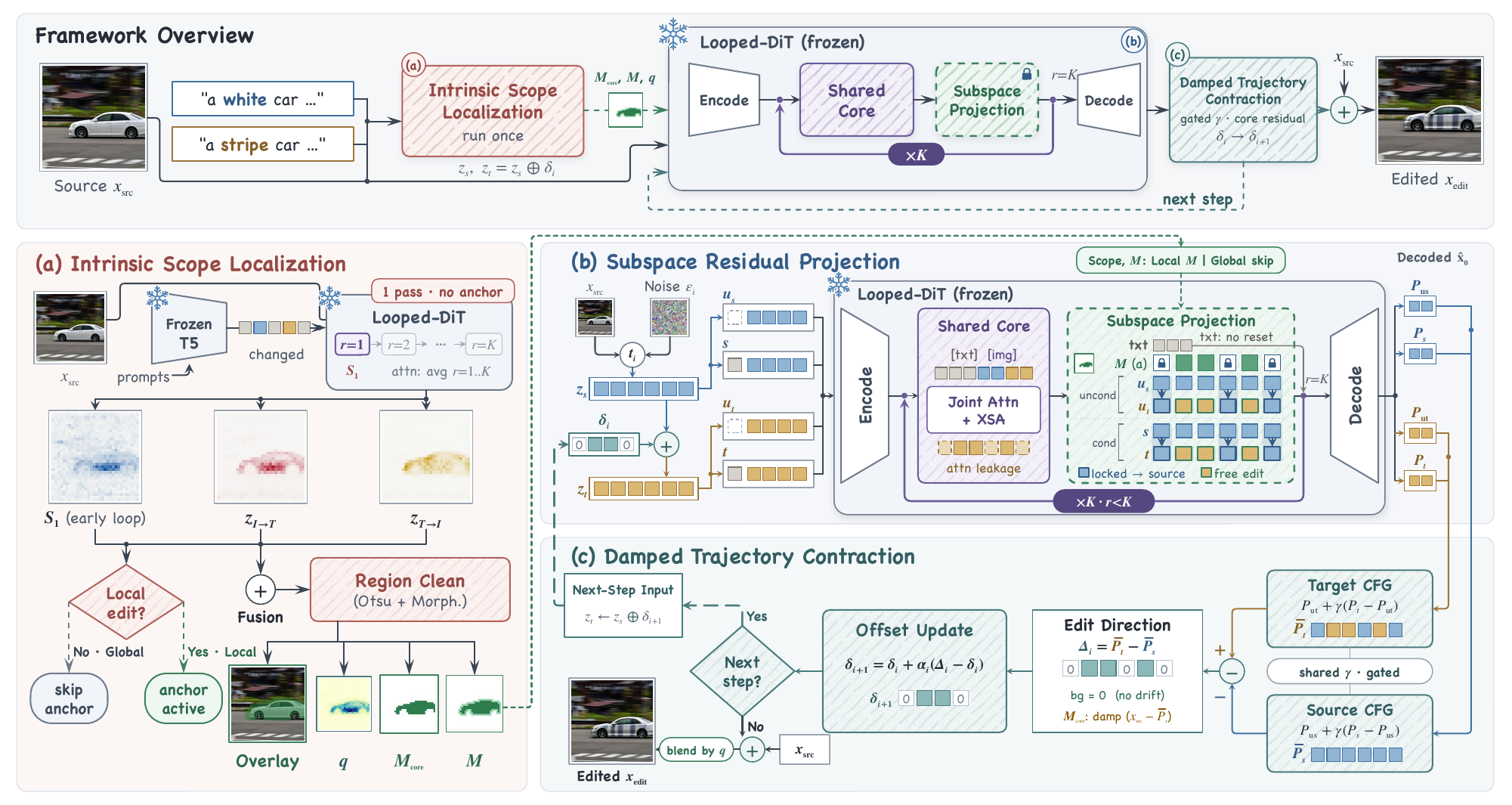}
    \caption{\textbf{Overview of LoopEdit.} (a) Intrinsic scope localization routes global vs.\ local edits from first-loop visual differences and fuses changed-word attention into editable regions ($M_{\text{core}}$, $M$) and spatial evidence $q$. (b) Subspace residual projection anchors off-region image tokens outside $M$ to the source branch after each pass while leaving text tokens free, paired with soft output blending via $q$. (c) Damped trajectory contraction applies gated, late-damped guidance and core residual control to contract background offsets without source ghosting.}
    \label{fig:framework}
\end{figure*}

\subsection{Intrinsic Scope Localization}
\label{sec:probe}

Resolving mask locking requires deciding both whether an edit is global or local and where a local edit lies before later loops spread changes into the background. Before sampling, LoopEdit runs one unanchored probe pass on $(c_s, c_t)$ using fixed noise independent of the editing seed (Fig.~\ref{fig:framework}a). Running the probe once per request amortizes its cost across seeds and makes routing deterministic. Inside core $B$, each pass $r = 1, \dots, K$ updates bimodal token states $h^{(r)} = (h_{\text{img}}^{(r)}, h_{\text{txt}}^{(r)})$; we read the visual difference $e^{(1)} = h_{t,\text{img}}^{(1)} - h_{s,\text{img}}^{(1)}$ at the flow midpoint $t_p$ right after the first loop, before cross-loop leakage degrades localization (App.~\ref{app:probe_diag}).

\paragraph{Deterministic scope gate.}
Global style edits shift tokens across the whole grid, while local edits concentrate changes on the target object or attribute. Let $S_1 = \|e^{(1)}\|_2$ be the per-token channel norm after Loop 1. A deterministic scope gate compares its spatial coefficient of variation over all image tokens, $\mathrm{CV}(S_1) = \operatorname{std}(S_1)/\operatorname{mean}(S_1)$, against a fixed threshold $\tau_{\text{cv}}$:
\begin{equation}
    \mathrm{Scope}(S_1) =
    \begin{cases}
        \text{Global}, & \text{if } \mathrm{CV}(S_1) < \tau_{\text{cv}}, \\
        \text{Local},  & \text{if } \mathrm{CV}(S_1) \ge \tau_{\text{cv}}.
    \end{cases}
    \label{eq:scope_gate}
\end{equation}
The global branch skips spatial projection so the whole canvas restyles freely, starts slightly later on the flow path to preserve layout, and keeps base guidance constant. The local branch builds dual-level editable token regions, starts earlier so new structure can form, applies per-loop projection with output fusion, and damps late-step guidance (Sec.~\ref{sec:ablation}).

\paragraph{Dual-level token regions and spatial evidence.}
On local edits, token-level alignment between $c_s$ and $c_t$ identifies the changed words on each side. From the same probe, we average the joint-attention weights inside $B$ across heads, blocks, and loops to form two directional maps over the $h \times w$ token grid: an image-to-text map $A_{I\to T}$ summing attention onto changed words, and a text-to-image map $A_{T\to I}$ averaging attention received from them. These maps complement $S_1$: changed-word attention locates newly inserted or deleted concepts whose $S_1$ moves weakly at first, while $S_1$ sharpens diffuse attention back onto changing tokens. Standardizing each grid map to zero mean and unit variance via $z(\cdot)$ ($z_{I\to T}$ and $z_{T\to I}$ in Fig.~\ref{fig:framework}a) and log-compressing the heavy-tailed $S_1$ at $t_p$ give the fused score
\begin{equation}
    \mathrm{Score} = z(A_{I\to T}) + z(A_{T\to I}) + z\bigl(\log(S_1 + \epsilon)\bigr),
    \label{eq:fusion_score}
\end{equation}
where $\epsilon$ is a small constant. Otsu thresholding~\cite{otsu1979threshold} binarizes $\mathrm{Score}$ without a manual cutoff, small-component filtering removes speckles, and binary hole filling closes interior gaps to prevent enclosed holes (Fig.~\ref{fig:motivation}a), yielding the un-dilated core region $M_{\text{core}}$. One-patch dilation adds a border margin around $M_{\text{core}}$ to form the dilated anchoring region $M \in \{0, 1\}^{h \times w}$. The two supports play complementary roles: $M$ bounds where the edit may move, while $M_{\text{core}}$ marks where the source must be forgotten. Aggregating the same fused score across early, midpoint, and late probe noise levels inside $M$, and smoothing to pixel resolution, also yields a continuous spatial evidence map $q$. Because $M$ acts in token space before decoder $C$, foreground tokens evolve without soft-weight damping while $C$ decodes smooth transitions without hard pixel seams (App.~\ref{app:impl}).

\subsection{Subspace Residual Projection}
\label{sec:anchor}

Intrinsic scope localization fixes the editable region $M$, but unconstrained passes through core $B$ still leak changes across tokens via joint and exclusive self-attention. Because deep supervision aligns all $K$ loop exits in one representation space before decoder $C$, each loop boundary provides an internal projection point (Fig.~\ref{fig:framework}b). At each sampling step, we batch the conditional pair $(c_s, c_t)$ and unconditional pair $(\varnothing, \varnothing)$ as four parallel lanes $(u_s, s, u_t, t)$. On local edits, subspace residual projection zeroes off-region visual differences ($e^{(r)} \leftarrow M \odot e^{(r)}$) after every pass $r = 1, \dots, K$ through \emph{intra-loop token anchoring}, replacing target image tokens outside $M$ with source image tokens on both conditional and unconditional pairs:
\begin{equation}
\begin{aligned}
    h_{t,\text{img}}^{(r)} &\leftarrow M \odot h_{t,\text{img}}^{(r)} + (1 - M) \odot h_{s,\text{img}}^{(r)}, \\
    h_{u_t,\text{img}}^{(r)} &\leftarrow M \odot h_{u_t,\text{img}}^{(r)} + (1 - M) \odot h_{u_s,\text{img}}^{(r)}.
\end{aligned}
\label{eq:anchor}
\end{equation}
Anchoring both pairs keeps the conditional and unconditional terms of classifier-free guidance aligned outside $M$. Text tokens $h_{\text{txt}}^{(r)}$ are never reset and re-enter the next pass alongside the anchored image tokens, so $c_t$ continues steering foreground synthesis inside $M$ while foreground and background tokens attend jointly across later loops and decoder $C$ for coherent lighting and borders. Because each pass of $B$ introduces a fresh hop of cross-token leakage, repeating this per-loop image-token writeback Eq.~\eqref{eq:anchor} after every pass prevents intermediate drift from building up across the $K$ passes. While writeback protects background representations throughout denoising, post-loop attention inside decoder $C$ can still introduce slight pixel shifts around edit borders. On local edits, LoopEdit therefore applies continuous output fusion as the soft counterpart of the same projection at the decoder exit, blending $x_{\text{src}} + \delta_N$ with $x_{\text{src}}$ through a smooth monotonic weight derived from $q$ so strong evidence keeps the full edit. In contrast, weak evidence damps residual border drift (Sec.~\ref{sec:ablation}).

\subsection{Damped Trajectory Contraction}
\label{sec:cfg}

Subspace residual projection suppresses leakage within each denoiser call, yet the outer update in Eq.~\eqref{eq:delta_update} still integrates any surviving residual under step weights $\alpha_i$ that grow steeply toward $t = 1$ (Fig.~\ref{fig:framework}c). After pass $K$, decoder $C$ maps the four lanes $(u_s, s, u_t, t)$ to clean RGB predictions $(P_{u_s}, P_s, P_{u_t}, P_t)$, which damped trajectory contraction stabilizes across steps.

\paragraph{Off-region residual contraction.}
Anchoring image tokens right at pass $K$ equalizes off-region inputs to decoder $C$, so decoded background predictions match closely on both pairs ($P_t \approx P_s$ and $P_{u_t} \approx P_{u_s}$, up to cross-token attention inside $C$). Outside the edited core (and therefore throughout $1 - M$), combining each branch with one shared base classifier-free guidance scale $\gamma_i$~\cite{ho2022cfg},
\begin{equation}
    \bar{P}_s = P_{u_s} + \gamma_i (P_s - P_{u_s}), \;\; \bar{P}_t = P_{u_t} + \gamma_i (P_t - P_{u_t}),
    \label{eq:sym_cfg}
\end{equation}
drives the guided difference $\Delta_i = \bar{P}_t - \bar{P}_s \approx 0$ outside $M$. Outside the edit region, Eq.~\eqref{eq:delta_update} therefore reduces to $\delta_{i+1} \approx (1 - \alpha_i)\,\delta_i$ (with $0 < \alpha_i \le 1$ when $t_{i+1} - t_i \le \epsilon_t$), actively contracting residual background offsets toward zero at every step (App.~\ref{app:derivation}).

\paragraph{Zero-edit identity and late-step damping.}
During mid-trajectory steps, target guidance adds a bounded gain proportional to the relative conditional difference between the target and source responses inside the active support ($M_{\text{core}}$ on local edits, or the full canvas on global edits), strengthening target edits without disturbing off-region symmetry. This difference-gated guidance reduces to symmetric identity at zero edit: when $c_s = c_t$ and $\delta_0 = 0$, the target and source responses match at every step, so the difference-gated gain and core correction vanish, reducing guidance to the shared scale $\gamma_i$ and returning $x_{\text{edit}} = x_{\text{src}}$ identically, unlike fixed asymmetric guidance scales. Near $t = 1$, the Euler step weight $\alpha_i$ grows as $1/(1 - t_i)$ up to the floor $\epsilon_t$, concentrating most cumulative weight onto the final steps after local structure has formed. On local edits, LoopEdit therefore applies \emph{symmetric late-step guidance damping} identically on both branches for $t_i > t_{\text{late}}$ while holding base guidance constant on global edits.

\paragraph{Core residual control and texture synthesis.}
Cross-step accumulation also has an in-region face: the source residual re-enters at every step. Rewriting the clean-space update target $x_{\text{src}} + \bar{P}_t - \bar{P}_s$ as $\bar{P}_t + (x_{\text{src}} - \bar{P}_s)$ exposes the cause: while $x_{\text{src}} - \bar{P}_s$ restores fine source detail outside the target, inside $M_{\text{core}}$ it re-injects contours of erased or replaced objects and leaves ghosting. From mid-trajectory onward on local edits, LoopEdit scales this term inside $M_{\text{core}}$ to $(1 - \beta)(x_{\text{src}} - \bar{P}_s)$, where $\beta \in [0, 1)$ rises adaptively with patch-level edit displacement relative to the source reconstruction residual so strongly displaced regions shed old outlines. Because fresh per-step noise blurs fine detail once source feedback is damped, LoopEdit freezes and reuses the core noise field over the second half of sampling so later steps build crisp, coherent replacement textures (App.~\ref{app:impl}).

\section{Experiments}
\label{sec:experiments}

\begin{table*}[t]
    \centering
    \footnotesize
    \renewcommand{\arraystretch}{0.94}
    \setlength{\tabcolsep}{2.5pt}
    \begin{tabular}{@{}llcccccccccc@{}}
        \toprule
        & & & & & \multicolumn{1}{c}{Structure} & \multicolumn{4}{c}{Background preservation} & \multicolumn{2}{c}{CLIP similarity} \\
        \cmidrule(lr){6-6}\cmidrule(lr){7-10}\cmidrule(lr){11-12}
        Method & Model (Params) & Time (s) $\downarrow$ & Inv.-free & No ext. & Distance $\downarrow$ & PSNR $\uparrow$ & LPIPS $\downarrow$ & MSE $\downarrow$ & SSIM $\uparrow$ & Whole $\uparrow$ & Edited $\uparrow$ \\
        \midrule
        \multicolumn{12}{@{}l}{\textit{Inversion-based baselines}} \\
        RF-Inversion~\cite{rout2025rfinversion} & FLUX.1-dev (12B) & 5.34 & $\times$ & $\checkmark$ & 64.61 & 17.97 & 242.00 & 221.24 & 64.92 & 25.29 & 22.91 \\
        Stable Flow~\cite{avrahami2025stableflow} & FLUX.1-dev (12B) & 14.05 & $\times$ & $\checkmark$ & 19.25 & 23.04 & 77.09 & 84.78 & 87.22 & 24.06 & 21.18 \\
        RF-Edit~\cite{wang2025rfsolver} & FLUX.1-dev (12B) & 5.74 & $\times$ & $\checkmark$ & 24.45 & 24.41 & 113.44 & 56.46 & 83.84 & 25.03 & 22.28 \\
        FireFlow~\cite{deng2025fireflow} & FLUX.1-dev (12B) & 1.82 & $\times$ & $\checkmark$ & 27.27 & 23.08 & 128.65 & 71.11 & 81.25 & 25.34 & 22.92 \\
        UniEdit-Flow~\cite{jiao2026unieditflow} & FLUX (12B) & -- & $\times$ & $\checkmark$ & \textbf{10.14} & 29.54 & 64.77 & 18.30 & 90.42 & 25.80 & 22.33 \\
        DirectEdit$^\dagger$~\cite{yang2026directedit} & FLUX.1-dev (12B) & -- & $\times$ & $\times$ & 17.94 & 32.63 & 35.45 & 25.05 & 93.49 & 25.39 & 22.45 \\
        \midrule
        \multicolumn{12}{@{}l}{\textit{Inversion-free baselines}} \\
        FlowEdit~\cite{kulikov2025flowedit} & SD3 Medium (2B) & \underline{1.63} & $\checkmark$ & $\checkmark$ & 27.24 & 22.13 & 105.46 & 87.34 & 83.48 & 26.83 & 23.67 \\
        InstantEdit~\cite{gong2025instantedit} & PeRFlow/SD1.5 (860M) & -- & $\checkmark$ & $\checkmark$ & 12.57 & 29.63 & 35.27 & 24.57 & 87.40 & 26.06 & 22.73 \\
        DRFS~\cite{beaudouin2026dvrf} & SD3.5 (2.5B/8.1B) & -- & $\checkmark$ & $\checkmark$ & \underline{12.00} & 26.97 & 55.83 & 30.76 & 89.41 & 26.45 & 23.17 \\
        WSSC~\cite{tang2026wssc} & FLUX.1-dev (12B) & -- & $\checkmark$ & $\checkmark$ & 30.95 & 26.17 & 54.02 & 39.24 & 90.60 & 25.52 & 23.05 \\
        \midrule
        LoopEdit (ours, $20\times 2$) & Looped-DiT B/16 (258M) & \textbf{0.66} & $\checkmark$ & $\checkmark$ & 16.77 & \underline{34.73} & \underline{28.69} & \underline{12.40} & \underline{96.90} & \textbf{27.14} & \textbf{23.89} \\
        LoopEdit (ours, $50\times 4$) & Looped-DiT B/16 (258M) & 1.89 & $\checkmark$ & $\checkmark$ & 13.20 & \textbf{36.63} & \textbf{22.19} & \textbf{8.69} & \textbf{97.65} & \underline{26.98} & \underline{23.81} \\
        \bottomrule
    \end{tabular}
    \caption{Text-guided editing on PIE-Bench (700 prompts). Time (s) is the median single-image latency on one NVIDIA RTX PRO 6000 Blackwell Server Edition GPU (``--'' denotes baselines not timed on this GPU). Structure Distance and LPIPS are $\times 10^3$, MSE $\times 10^4$, and SSIM $\times 10^2$. Bold: best; underline: second best. Inv.-free: no inversion; No ext.: no user or external masks; $^\dagger$DirectEdit uses Qwen3-VL and SAM.}
    \label{tab:main_quant}
\end{table*}

\subsection{Implementation Details}
\label{sec:exp_setup}

\begin{figure*}[t]
    \centering
    \includegraphics[width=\textwidth]{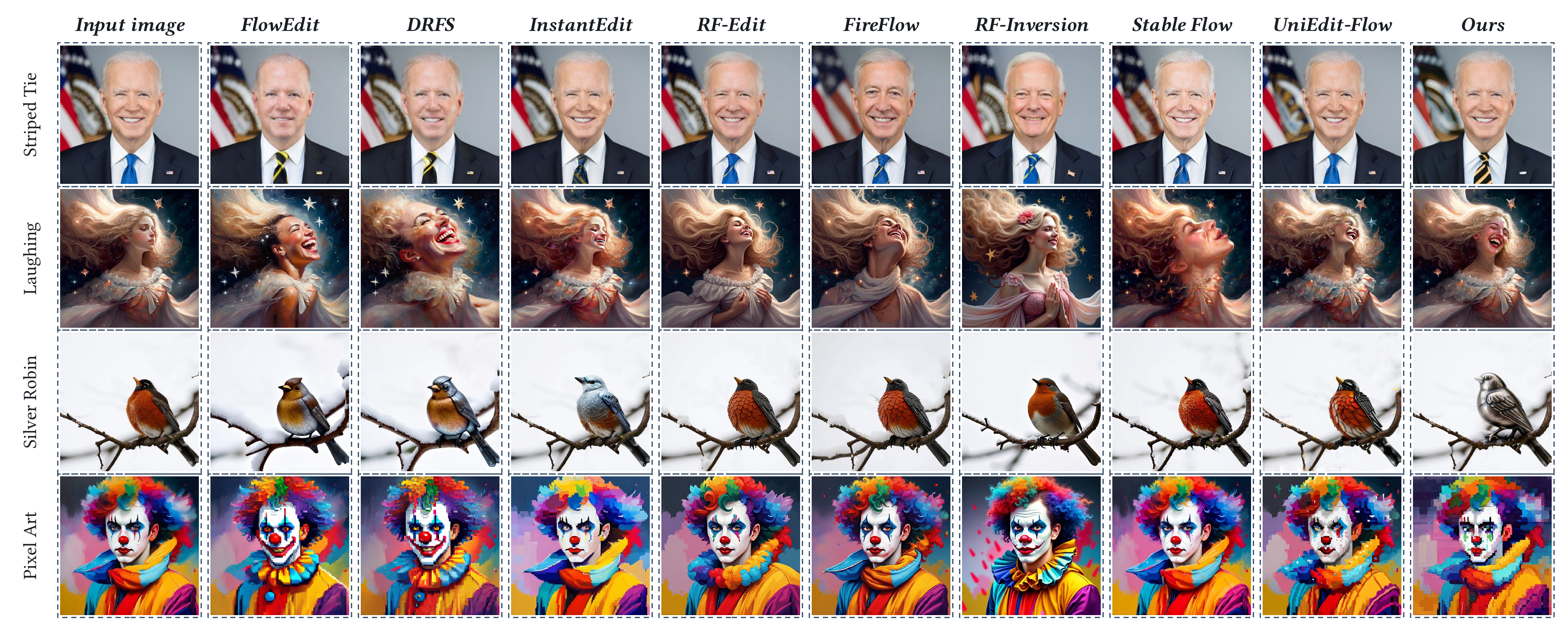}
    \caption{\textbf{Qualitative comparison with eight flow editors on four PIE-Bench prompts}. Step-only transport methods leak edits into faces, backgrounds, and expressions, while inversion-based and distilled editors over-constrain local changes (Rows 1 to 3) and largely stall on global stylization (Row 4); LoopEdit completes all four edits with unedited regions intact.}
    \label{fig:qual}
\end{figure*}

\paragraph{Experiments settings.}
All experiments use frozen pixel-space Looped-DiT B/16~\cite{chng2026looped} with 258M parameters, a $(6, 5, 6)$ block split across $A/B/C$, and frozen FLAN-T5-Large~\cite{chung2024flant5}, evaluated at $512 \times 512$ ($16 \times 16$ patches, $32 \times 32$ token grid) in \texttt{bfloat16}. We evaluate our standard $50 \times 4$ schedule ($N = 50, K = 4$) alongside a fast $20 \times 2$ schedule ($N = 20, K = 2$) under one shared hyperparameter setting across all prompts: midpoint probe $t_p = 0.5$, gate threshold $\tau_{\text{cv}} = 0.3$, $t_{\text{start}} = 0.05$ (local) or $0.10$ (global), base guidance $\gamma = 6.0$ damped to $3.0$ for $t_i > t_{\text{late}} = 0.9$ on local edits, and floor $\epsilon_t = 0.05$. All per-image latencies and peak GPU memory are measured on one idle NVIDIA RTX PRO 6000 Blackwell Server Edition GPU.
% baselines
We compare against ten training-free diffusion and flow editors grouped into inversion-based~\cite{rout2025rfinversion, avrahami2025stableflow, wang2025rfsolver, deng2025fireflow, jiao2026unieditflow, yang2026directedit} and inversion-free~\cite{kulikov2025flowedit, gong2025instantedit, beaudouin2026dvrf, tang2026wssc} paradigms (listed in Tab.~\ref{tab:main_quant}). Table~\ref{tab:main_quant} compiles published PIE-Bench quality metrics on each method's native backbone as a system-level comparison, while qualitative comparisons (Fig.~\ref{fig:qual}), single-image latencies (Tab.~\ref{tab:main_quant}), and compute benchmarks (Fig.~\ref{fig:teaser}) run official code under one protocol (App.~\ref{app:impl}).

\paragraph{Evaluation metrics.}
We evaluate LoopEdit on the full PIE-Bench~\cite{ju2024direct}, which contains 700 prompts across 10 editing categories, including 80 style-transfer prompts. To ensure robust evaluation, we run each prompt with three random seeds (0, 1, and 2), average the results across seeds for each prompt, and then compute the uniform average across prompts.
Following the standard PIE-Bench evaluation protocol, we assess structural preservation and image fidelity using DINO-ViT Structure Distance~\cite{tumanyan2022splice,caron2021dino}, background PSNR, LPIPS~\cite{zhang2018lpips}, MSE, and SSIM~\cite{wang2004ssim}, all computed outside the annotated editing masks. These background-based metrics are evaluated on the 556 prompts with non-empty background masks. To assess semantic alignment, we additionally report CLIP similarity~\cite{radford2021clip} for both the full generated image and the edited region, measuring consistency with the target instruction at the global and local levels, respectively. All annotated masks are used exclusively to define evaluation regions and are never provided to the editing model or used to guide the editing process.

\subsection{Quantitative Experiment}
\label{sec:baselines}

\paragraph{Comparison with baselines.}
In Tab.~\ref{tab:main_quant}, both LoopEdit schedules outperform all ten compared baselines on six of the seven quality metrics, taking the top two positions on every background preservation metric and both CLIP similarity metrics while staying competitive on structure distance. Even without an external vision-language segmentor, the standard $50 \times 4$ schedule lowers background LPIPS by 37\% and cuts background MSE by nearly two-thirds relative to mask-assisted inversion (DirectEdit), while the fast $20 \times 2$ schedule remains ahead of every baseline on all four preservation metrics with comparable edited-region CLIP alignment. Prior paradigms trade semantic alignment against background fidelity. Step-only inversion-free transport (such as FlowEdit) achieves strong semantic alignment by letting edits spill into unrelated regions, while mask-free inversion editors retain structure at the cost of weaker target alignment and residual background drift. Disabling spatial protection on our own 258M backbone (w/o Subspace residual projection in Tab.~\ref{tab:ablation}) reproduces the same high-drift regime, while restoring per-loop projection and output fusion recovers background fidelity on the identical model. This six-of-seven lead holds across the 17-baseline extended comparison as well (App.~\ref{app:ext_quant}).

\begin{table}[t]
    \centering
    \footnotesize
    \setlength{\tabcolsep}{2.0pt}
    \renewcommand{\arraystretch}{1.05}
    \resizebox{\columnwidth}{!}{%
    \begin{tabular}{@{}lcccccccc@{}}
        \toprule
        & Struct. & \multicolumn{4}{c}{Preservation} & \multicolumn{2}{c}{CLIP} & Region \\
        \cmidrule(lr){2-2}\cmidrule(lr){3-6}\cmidrule(lr){7-8}\cmidrule(lr){9-9}
        Variant & Dist. $\downarrow$ & PSNR $\uparrow$ & LPIPS $\downarrow$ & MSE $\downarrow$ & SSIM $\uparrow$ & Whole $\uparrow$ & Edited $\uparrow$ & IoU $\uparrow$ \\
        \midrule
        w/o Intrinsic scope localization & 20.27 & 30.19 & 51.31 & 21.17 & 94.52 & \underline{27.55} & \textbf{24.30} & 0.400 \\
        w/o Subspace residual projection$^\dagger$ & 26.13 & 25.78 & 73.04 & 37.59 & 92.28 & \textbf{27.75} & \textbf{24.30} & -- \\
        w/o Damped trajectory contraction & \underline{13.25} & \underline{36.13} & \underline{24.44} & \underline{8.78} & \underline{97.46} & 27.00 & 23.84 & -- \\
        \midrule
        Full (ours) & \textbf{13.20} & \textbf{36.63} & \textbf{22.19} & \textbf{8.69} & \textbf{97.65} & 26.98 & 23.81 & \textbf{0.461} \\
        \bottomrule
    \end{tabular}%
    }
    \caption{Core-mechanism ablation on PIE-Bench (700 prompts, 3 seeds; same metric scales as Tab.~\ref{tab:main_quant}). Bold: best; underline: second best within the group. IoU: overlap between binary region $M$ and annotated edit masks on the 515 eligible local prompts (``--'' marks no region or the same region as Full). $^\dagger$Unconstrained projection reference whose higher CLIP stems from off-target canvas drift.}
    \label{tab:ablation}
\end{table}

\paragraph{Efficiency comparison.}
Eliminating VAE encoding, backward inversion, and multi-billion-parameter attention gives LoopEdit the lowest compute and peak memory among all timed editors (4.4 GiB, about a quarter of the lightest 2B baseline; Fig.~\ref{fig:teaser}, bottom). On one RTX PRO 6000 GPU, the fast $20 \times 2$ schedule is the quickest editor in Tab.~\ref{tab:main_quant}, $2.5\times$ faster than the fastest timed baseline, while the standard $50 \times 4$ schedule uses roughly half of FlowEdit's compute. Because Looped-DiT accepts shallower step and loop budgets without retraining, its cost scales down cleanly for latency-critical use (App.~\ref{app:efficiency}).

\begin{figure}[t]
    \centering
    \includegraphics[width=\columnwidth]{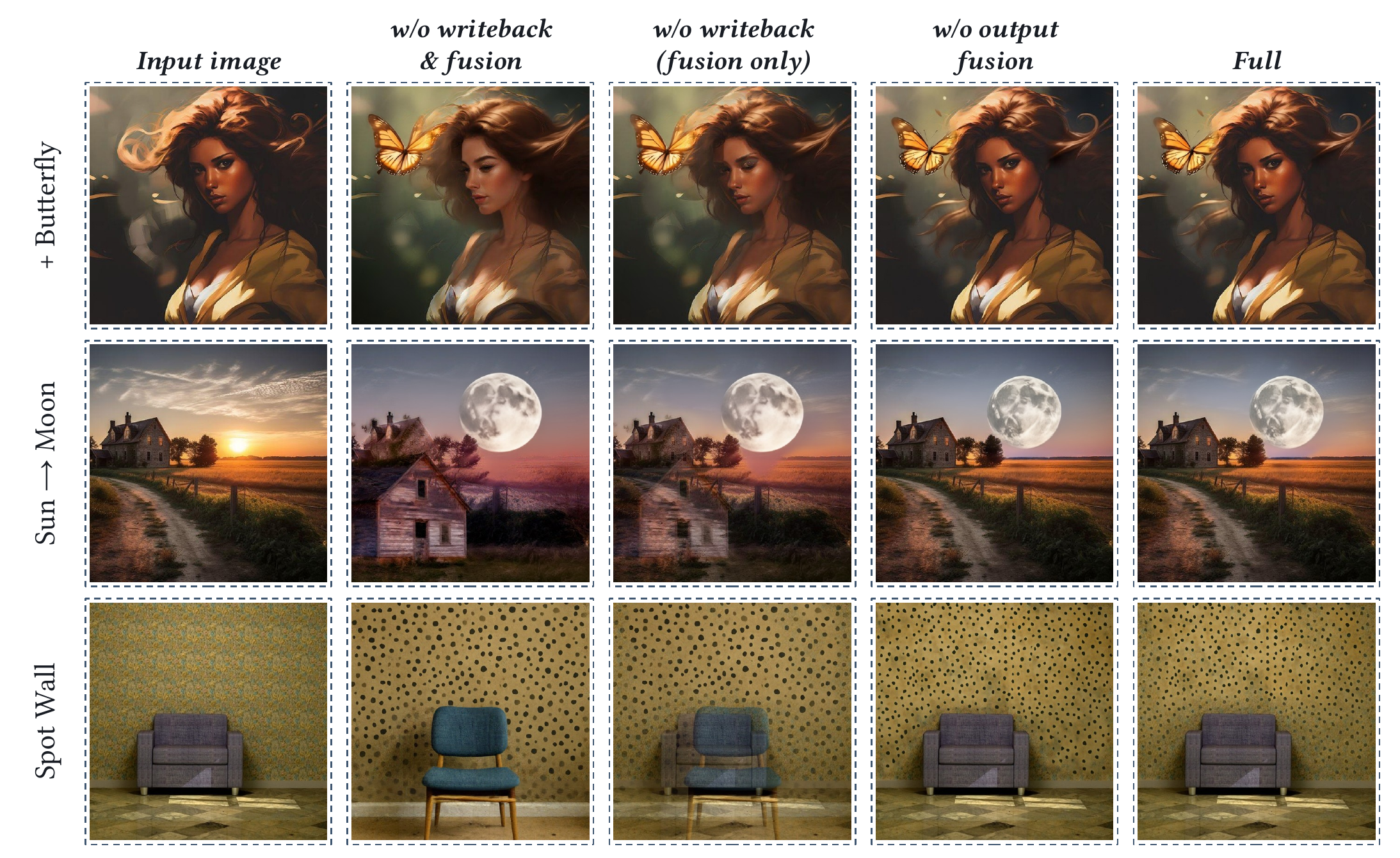}
    \caption{\textbf{Visual ablation results.} Visual breakdown of subspace residual projection on three PIE-Bench prompts (per-loop writeback and output fusion; quantitative scores in Tab.~\ref{tab:ablation}). Disabling both redraws facial identity, hallucinates a duplicate house on the path, and swaps the armchair for a wooden chair; keeping output fusion alone leaves ghosted structures and double-exposed furniture; pairing per-loop writeback with output fusion trims subtle residual border shifts.}
    \label{fig:ablation}
\end{figure}

\subsection{Qualitative Experiment}

Figure~\ref{fig:qual} confirms these trade-offs visually across local edits (Rows 1 to 3) and global stylization (Row 4). Step-only transport methods apply the requested change by letting edits leak across the scene, distorting facial identity in Rows 1 and 2, repainting the bird while altering the snowy branch in Row 3, and shifting the clown's expression in Row 4. Conversely, inversion-based and distilled editors over-constrain trajectories toward the source: they miss local attribute, expression, and material edits in Rows 1 to 3 (leaving the orange-breasted robin largely unchanged or altering its species) while still drifting in pose or background details, and largely stall on global pixelation in Row 4. LoopEdit succeeds across all four prompts, preserving faces, clothing, and snowy branches on local edits via subspace projection while routing Row 4 to the global branch for clean full-canvas stylization.

\subsection{Ablation study}
\label{sec:ablation}

\paragraph{Core component ablation.}
Table~\ref{tab:ablation} ablates the three core mechanisms of Sec.~\ref{sec:method} while holding core residual control fixed. Dropping changed-word attention from localization (w/o Intrinsic scope localization) lowers region IoU from 0.461 to 0.400 and more than doubles background LPIPS, as the broader $S_1$ response spills over background tokens. Disabling subspace residual projection (w/o Subspace residual projection) reverts to unconstrained transport, inflating background LPIPS more than threefold; the higher raw CLIP of these two variants stems from off-target drift across the canvas. Holding guidance constant near $t = 1$ w/o Damped trajectory contraction) lets steep final step weights amplify residual background shifts for negligible semantic change, leaving Full strongest on structure distance, all four preservation metrics, and region IoU.

\paragraph{Fine-grained controls and core residual synthesis.}
Output fusion alone leaves ghosted structures and double exposures (Fig.~\ref{fig:ablation}). At fixed $N=50$ and $K=4$, increasing writeback frequency from once to twice to four times per step improves structure distance and all four background metrics at each increment, while Edited CLIP rises slightly and Whole CLIP changes little. Damping only the target branch breaks zero-edit symmetry and trails Full on all seven metrics. With spatial protection fixed, source-residual correction and core noise reuse raise Edited CLIP from 23.18 to 23.81 on PIE-Bench, giving a paired gain of $+0.767$ (95\% CI $[0.639, 0.902]$) on the 576 local prompts alongside cleaner object removal and material changes (App.~\ref{app:ablations}).
\begin{figure}[ht]
    \centering
    \includegraphics[width=\columnwidth]
    {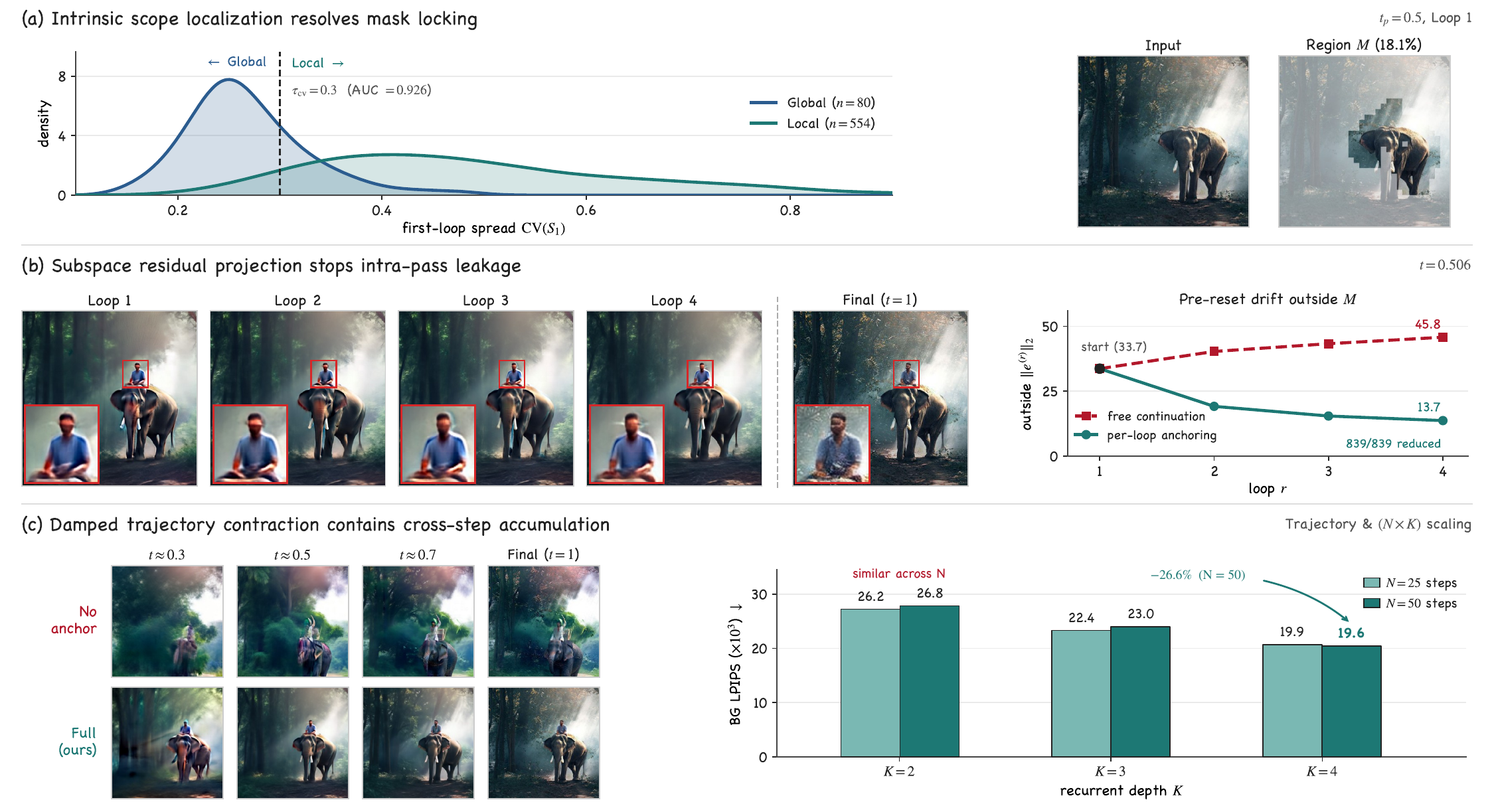}
    \caption{\textbf{Mechanism analysis}.
    \textbf{(a)} First-loop spread $\mathrm{CV}(S_1)$
    and the resulting edit region $M$.
    \textbf{(b)} Predictions across four loops at a midpoint
    step and drift outside $M$ before writeback.
    \textbf{(c)} Trajectories with and without anchoring (left).
    The scaling plot (right) reports mean background LPIPS
    across the 15 requests with nonempty backgrounds in the
    20-request timing subset at seed~0
    (Tab.~\ref{tab:efficiency}).}
    \label{fig:loop_analysis}
\end{figure}

\section{Analysis}
\label{sec:analysis}

\paragraph{Intrinsic scope localization resolves mask locking.}
Mask locking arises when a hard pixel mask blocks a global restyle or leaves enclosed holes that freeze missed target pixels. LoopEdit resolves both inside the denoiser. At $r = 1$, $\mathrm{CV}(S_1)$ separates global style from local edits across $\tau_{\text{cv}}$ (Fig.~\ref{fig:loop_analysis}a, left); scope and localization AUC then fall from Loop 1 to Loop 4 at every noise level as cross-loop attention blurs selectivity. On local edits, attention fusion, hole filling, and one-patch dilation turn $S_1$ into a gap-free binary token region $M$ (Fig.~\ref{fig:loop_analysis}a, right). Because $M$ acts on tokens before decoder $C$ and output fusion applies a smooth evidence weight without hard clipping, $C$ renders lighting across the boundary without seams (App.~\ref{app:probe_diag}).

\paragraph{Subspace residual projection stops intra-pass leakage.}
In Fig.~\ref{fig:loop_analysis}b, Loop~1 establishes the rider's
pose, and later loops refine the rider while preserving the forest.
Across 12 traced local edits, mean drift outside $M$ increases
from Loop~1 to Loop~4 in all 12 cases without projection and
in none with per-loop projection.
Final-loop, every-other-loop, and per-loop writeback all reset off-region image tokens immediately before decoding. The gains from earlier resets therefore show that intervening between passes also improves background preservation in the final image (Sec.~\ref{sec:ablation}; App.~\ref{app:ablations}).

\paragraph{Damped trajectory contraction contains
cross-step accumulation.}
Near $t=1$, larger Euler weights give residual prediction errors
more influence on the final image.
Outside $M$, projection keeps $\Delta_i$ small, and symmetric
late-step damping limits the effect of remaining discrepancies
(Sec.~\ref{sec:cfg}).
Inside $M_{\text{core}}$, residual control reduces ghosting
at a cost in background fidelity.
Without anchoring, the forest fades, and the elephant begins
to change near $t \approx 0.3$
(Fig.~\ref{fig:loop_analysis}c, left).
On the timing subset (right), mean background LPIPS changes
little when $N$ doubles at $K=2$ and falls as $K$ increases
at both step budgets.
Increasing $K$ adds both refinement passes and writebacks.
TOur fixed-depth comparison in Sec.~\ref{sec:ablation} isolates the effect of writeback frequency (App.~\ref{app:efficiency})

\section{Conclusion}
\label{sec:conclusion}

We presented LoopEdit, a training-free framework for image editing via internal residual subspace control in a frozen pixel-space Looped-DiT, without inversion or external segmentation. 
% By combining intrinsic scope localization, subspace residual projection, and damped trajectory contraction, LoopEdit addresses mask locking, intra-pass leakage, and cross-step error accumulation while preserving exact zero-edit identity.
On PIE-Bench, LoopEdit surpasses editors with backbones tens of times larger on six of seven metrics, while achieving stronger background preservation and CLIP alignment at substantially lower computational and memory costs. 
% Its main limitation is the fixed editable region, which may miss large spatial expansions and non-rigid pose changes; aggressive contour suppression can also compromise structural fidelity. 
Future work will explore dynamic region refinement during sampling.

{
    \small
    \bibliographystyle{ieeenat_fullname}
    \bibliography{main}
}

% Appendix / Supplementary Material
% Comment out the line below when compiling the 8-page main paper only.
\clearpage
\appendix
\renewcommand{\thefigure}{A\arabic{figure}}
\renewcommand{\thetable}{A\arabic{table}}
\setcounter{figure}{0}
\setcounter{table}{0}

\section{Mathematical Derivations and Theoretical Guarantees}
\label{app:derivation}

\subsection{Clean-space residual ODE and Euler discretization}
Under linear flow interpolation $z(t) = t x + (1 - t)\varepsilon$ ($t \in [0, 1)$, $\varepsilon \sim \mathcal{N}(0, \sigma_\varepsilon^2 I)$) with coupled source-target trajectories~\cite{kulikov2025flowedit, beaudouin2026dvrf}, differentiating with respect to $t$ gives $dz/dt = x - \varepsilon$. Solving for $\varepsilon = (z(t) - t x)/(1 - t)$ eliminates the noise term from the velocity field for $t \in [0, 1)$:
\begin{equation}
    v(z, t) = x - \frac{z - t x}{1 - t} = \frac{x - z}{1 - t}.
\end{equation}
Replacing $x$ with the denoiser's clean prediction yields the clean-prediction velocity parameterization on $[0, 1)$. Define the edit residual $\delta(t) = z_{\text{tgt}}(t) - z_{\text{src}}(t)$ between trajectories governed by $dz_{\text{tgt}}/dt = v_{\text{tgt}}(z_{\text{tgt}}, t)$ and $dz_{\text{src}}/dt = v_{\text{src}}(z_{\text{src}}, t)$, initialized at $\delta(t_{\text{start}}) = 0$. At $t = 1$, $z_{\text{src}}(1) = x_{\text{src}}$, so $z_{\text{tgt}}(1) = x_{\text{src}} + \delta(1)$. Evaluating the difference at step $t_i < 1$ on coupled noisy states $z_{s,i}$ and $z_{t,i} = z_{s,i} + \delta_i$ (where the shared draw $\varepsilon_i$ cancels in $z_{t,i} - z_{s,i} = \delta_i$) with guided clean predictions $\bar{P}_s$ on $(z_{s,i}, c_s)$, $\bar{P}_t$ on $(z_{t,i}, c_t)$, and $\Delta_i = \bar{P}_t - \bar{P}_s$ gives
\begin{equation}
\begin{aligned}
    \frac{d\delta}{dt}\Big|_{t_i}
    &= v_{\text{tgt}}(z_{t,i}, t_i) - v_{\text{src}}(z_{s,i}, t_i) \\
    &= \frac{(\bar{P}_t - z_{t,i}) - (\bar{P}_s - z_{s,i})}{1 - t_i} \\
    &= \frac{\Delta_i - \delta_i}{1 - t_i}.
\end{aligned}
\end{equation}
Taking one explicit Euler step of size $\Delta t_i = t_{i+1} - t_i$ and clamping the denominator by a floor $\epsilon_t > 0$ yields Eq.~\eqref{eq:delta_update} in the main text:
\begin{equation}
\begin{aligned}
    \delta_{i+1} &= \delta_i + \alpha_i(\Delta_i - \delta_i), \\
    \alpha_i &= \frac{\Delta t_i}{\max(1 - t_i, \epsilon_t)}.
\end{aligned}
\end{equation}

\subsection{Off-region contraction under intra-loop anchoring}
Outside the editable region ($1 - M$), intra-loop token anchoring resets $h_{t,\text{img}}^{(r)} = h_{s,\text{img}}^{(r)}$ and $h_{u_t,\text{img}}^{(r)} = h_{u_s,\text{img}}^{(r)}$ after every loop $r = 1, \dots, K$, including right before the shared decoder $C$. Up to joint attention with unanchored foreground and text tokens inside the post-loop blocks of $C$, decoded background predictions therefore satisfy $P_t \approx P_s$ and $P_{u_t} \approx P_{u_s}$. Under shared base guidance Eq.~\eqref{eq:sym_cfg}, with difference-gated extra target gain restricted to $M_{\text{core}}$ on local edits, this drives $\Delta_i = \bar{P}_t - \bar{P}_s \approx 0$ on $1 - M$. Substituting $\Delta_i \approx 0$ into Eq.~\eqref{eq:delta_update} gives the contraction relation
\begin{equation}
\begin{aligned}
    \delta_{i+1}\big|_{1-M} &\approx (1 - \alpha_i)\,\delta_i\big|_{1-M}, \\
    0 < \Delta t_i \le \epsilon_t &\implies 1 - \alpha_i \in [0, 1).
\end{aligned}
\end{equation}
Any residual background offset thus contracts monotonically toward zero across steps, and continuous output fusion weighted by the spatial evidence map $q$ further attenuates residual post-decoder pixel shifts where spatial evidence is weak.

\subsection{Exact zero-edit identity versus fixed asymmetric guidance}
When $c_s = c_t$, token-level alignment detects no changed words and pre-sampling routing returns $x_{\text{edit}} = x_{\text{src}}$ directly. Inside the residual sampler itself, we also prove by induction on $i = 0, \dots, N$ that $c_s = c_t$ gives $\delta_i = 0$ identically for any $x_{\text{src}} \in [-1, 1]^{H \times W \times 3}$. The base case holds by $\delta_0 = 0$. Assume $\delta_i = 0$ at step $i$; then $z_{t,i} = z_{s,i} + \delta_i = z_{s,i}$, so both unconditional inputs $(z_{s,i}, \varnothing), (z_{t,i}, \varnothing)$ and conditional inputs $(z_{s,i}, c_s), (z_{t,i}, c_t)$ coincide. Because $A$, $B$, and $C$ are deterministic and token anchoring copies identical tensors onto themselves, $P_{u_t} = P_{u_s}$ and $P_t = P_s$, so the conditional responses satisfy $d_{t,i} = P_t - P_{u_t} = P_s - P_{u_s} = d_{s,i}$. With positive denominator floors ($10^{-12}$ for the guidance ratio and $0.08^2$ for the residual correction), every control term vanishes at step $i$:
\begin{equation}
\begin{gathered}
    g_i = 0, \quad \beta_i = 0, \quad (P_{u_t} - P_{u_s}) - \delta_i = 0 \\
    \Longrightarrow\; \Delta_i = \bar{P}_t - \bar{P}_s = 0 \;\Longrightarrow\; \delta_{i+1} = 0,
\end{gathered}
\end{equation}
and post-step-8 contraction preserves $\delta = 0$. By induction $\delta_N = 0$, giving $x_{\text{src}} + \delta_N = x_{\text{src}}$ and exact invariance under continuous output fusion. By contrast, fixed asymmetric guidance scales ($\gamma_t \neq \gamma_s$ independent of $d_{t,i} - d_{s,i}$) inject drift already from $\delta_0 = 0$ whenever $P_s \neq P_{u_s}$:
\begin{equation}
    \Delta_0^{\text{asym}} = (\gamma_t - \gamma_s)(P_s - P_{u_s}) \neq 0.
\end{equation}

\section{Probe Diagnostics and Cross-Loop Drift Analysis}
\label{app:probe_diag}

\begin{table}[t]
    \centering
    \footnotesize
    \setlength{\tabcolsep}{4pt}
    \begin{tabular}{@{}lcc@{}}
        \toprule
        Noise & Localization AUC & Style-vs.-local AUC \\
        level $t$ & ($r = 1 \to 4$) & ($r = 1 \to 4$) \\
        \midrule
        0.1 & $0.767 \to 0.726$ & $0.910 \to 0.783$ \\
        0.3 & $\underline{0.832} \to 0.781$ & $\underline{0.924} \to 0.841$ \\
        \textbf{0.5} & $\mathbf{0.837} \to 0.782$ & $\mathbf{0.926} \to 0.852$ \\
        0.7 & $0.821 \to 0.762$ & $0.911 \to 0.810$ \\
        0.9 & $0.766 \to 0.717$ & $0.869 \to 0.758$ \\
        \bottomrule
    \end{tabular}
    \caption{Post-hoc probe diagnostic on PIE-Bench across noise levels $t$ and loops $r$. Localization AUC evaluates $S_r$ against annotated edit masks on local prompts ($n = 515$); style-vs.-local AUC evaluates $\mathrm{CV}(S_r)$ separating 80 style from 620 non-style prompts. Bold: best Loop 1 score; underline: second-best Loop 1 score.}
    \label{tab:probe_loc}

    \bigskip

    \setlength{\tabcolsep}{3pt}
    \begin{tabular}{@{}lccc@{}}
        \toprule
        Signal / Support & AUC/IoU $\uparrow$ & Area & Note \\
        \midrule
        \multicolumn{4}{@{}l}{\textit{Probe representation AUC ($n = 90$ local prompts at $t_p = 0.5$)}} \\
        Decoded pixels & 0.725 & -- & Pixel baseline \\
        Loop-1 $S_1$ & \underline{0.840} & -- & Pre-decoder norm \\
        Fused score Eq.~\eqref{eq:fusion_score} & \textbf{0.891} & -- & 94\% win vs.\ pixels \\
        \midrule
        \multicolumn{4}{@{}l}{\textit{Binary region IoU ($n = 515$ local prompts)}} \\
        $S_1$ only & 0.400 & 59\% & 46\% off-target share \\
        Attention only & \underline{0.410} & -- & Offline attention \\
        Full region $M$ & \textbf{0.461} & 33\% & 18\% off-target share \\
        Full $M$ (pilot) & -- & 36.7\% & 78.4\% in GT mask \\
        \bottomrule
    \end{tabular}
    \caption{Representation and spatial-support diagnostics at $t_p = 0.5$ on PIE-Bench. Top: AUC against annotated masks on $n = 90$ local prompts. Bottom: IoU against annotated masks ($n = 515$); for Full region $M$, a 100-request pilot yields 36.7\% canvas coverage with 78.4\% of $M$ inside the ground-truth edit mask. Bold: best; underline: second best within each group.}
    \label{tab:probe_rep}
\end{table}

\begin{figure*}[t]
    \centering
    \includegraphics[width=\textwidth]{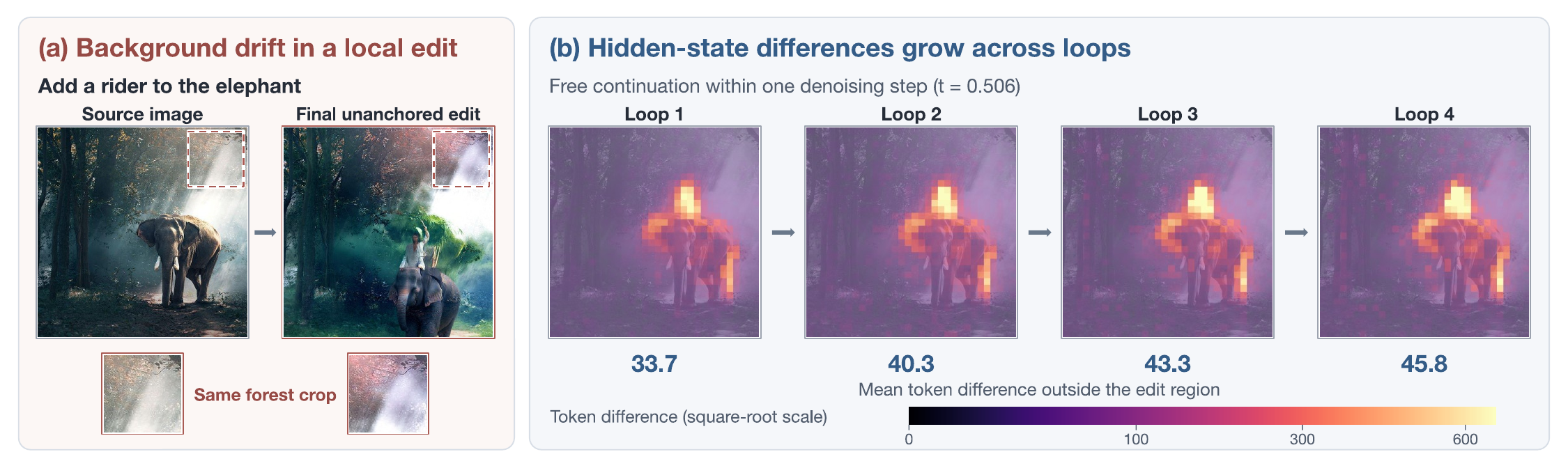}
    \caption{\textbf{Cross-loop drift on a local edit} (\emph{add a rider to the elephant}, seed 0). \textbf{(a)} Unanchored sampling shifts forest color and texture. \textbf{(b)} Within one midpoint step ($t = 0.506$), outside hidden drift grows from 33.7 (Loop 1) to 45.8 (Loop 4), showing drift spreads across unanchored loops.}
    \label{fig:elephant_drift}
\end{figure*}

LoopEdit probes at the flow midpoint $t_p = 0.5$ because intermediate noise balances coarse semantic layout against local spatial detail, and reads $S_1$ after the first loop ($r = 1$) before joint and exclusive self-attention diffuse selectivity across passes (Tab.~\ref{tab:probe_loc}). On local prompts, fusing $S_1$ with changed-word attention suppresses the failure modes of both cues: $S_1$ sharpens diffuse attention maps onto changing tokens, while changed-word attention locates inserted or deleted concepts whose early hidden-norm shift is weak, reducing off-target coverage and raising region IoU over either signal alone (Tab.~\ref{tab:probe_rep}). Figure~\ref{fig:elephant_drift} visualizes the spatial growth of unanchored hidden-state drift from Loop 1 to Loop 4 on \emph{add a rider to the elephant}, complementing Fig.~\ref{fig:motivation}b and Fig.~\ref{fig:loop_analysis}b.

\section{Implementation Specifications and Complete Formulation}
\label{app:impl}

\subsection{Mathematical formulation of spatial evidence and trajectory controls}

\paragraph{Branch-merged directional attention.}
For each direction $d \in \{I{\to}T, T{\to}I\}$, attention weights are averaged across all 12 heads, 5 core blocks, and $K = 4$ loops: $A_d^{(s)}$ and $A_d^{(t)}$ sum image-to-text attention onto changed tokens $(I_s, I_t)$ for $d = I{\to}T$, and average text-to-image attention from $(I_s, I_t)$ for $d = T{\to}I$. Using grid standardization $z(X) = (X - \operatorname{mean}(X)) / (\operatorname{std}(X) + \epsilon)$ with $\epsilon = 10^{-6}$, non-empty branches merge before entering $z(A_d)$ in Eq.~\eqref{eq:fusion_score}:
\begin{equation}
    A_d =
    \begin{cases}
        z\bigl(A_d^{(s)}\bigr) + z\bigl(A_d^{(t)}\bigr), & I_s \neq \varnothing,\; I_t \neq \varnothing, \\
        A_d^{(t)}, & I_s = \varnothing,\; I_t \neq \varnothing, \\
        A_d^{(s)}, & I_s \neq \varnothing,\; I_t = \varnothing.
    \end{cases}
\end{equation}

\paragraph{Multi-timestep spatial evidence and output fusion.}
Averaging Eq.~\eqref{eq:fusion_score} over $t \in \{0.3, 0.5, 0.7\}$ and applying a Gaussian filter ($\sigma = 1.0$) produces $G = \mathcal{G}_{\sigma=1.0}\!\bigl(\tfrac{1}{3}\sum_{t \in \{0.3, 0.5, 0.7\}} \mathrm{Score}_t\bigr)$. Normalized average-tie mid-ranks inside $M$ ($0$ outside) are bilinearly upsampled to pixel resolution $q \in [0, 1]^{512 \times 512}$. Let $I_{\text{src}} = \operatorname{uint8}(x_{\text{src}})$ and $I_{\text{raw}} = \operatorname{uint8}(x_{\text{src}} + \delta_N) \in \{0, \dots, 255\}^{512 \times 512 \times 3}$ denote 8-bit quantized images (mapped from $[-1, 1]$ via $\operatorname{clamp}(y, -1, 1) \cdot 127.5 + 128.0$); on local edits, continuous output fusion blends in 8-bit RGB:
\begin{equation}
\begin{aligned}
    q_{\text{tok}}(p) &=
    \begin{cases}
        \tfrac{\operatorname{rank}_M(G(p)) - 0.5}{|M|}, & p \in M, \\
        0, & p \notin M,
    \end{cases} \\
    \tilde{q} &= \operatorname{clip}\!\bigl((q - 0.17)/0.63,\, 0,\, 1\bigr), \\
    \alpha(q) &= 0.51 + 0.49\,(3\tilde{q}^2 - 2\tilde{q}^3), \\
    \tilde{I} &= I_{\text{src}} + \alpha(q) \odot (I_{\text{raw}} - I_{\text{src}}), \\
    I_{\text{out}} &= \operatorname{clip}\!\bigl(\operatorname{round}(\tilde{I}),\, 0,\, 255\bigr).
\end{aligned}
\end{equation}

\paragraph{Difference-gated target guidance.}
On steps $9 \le k \le 37$ ($i = k - 1$), let $d_{s,i} = P_s - P_{u_s}$ and $d_{t,i} = P_t - P_{u_t}$, and let $\Omega$ denote the active support ($\Omega = M_{\text{core}}^{\uparrow}$ with $g_{\max} = 8.0$ on local edits, or $\Omega = \mathbf{1}$ with $g_{\max} = 4.0$ globally). Target guidance adds a bounded difference-gated gain over $\Omega$:
\begin{equation}
\begin{aligned}
    g_i &= g_{\max} \min\!\left(1,\, \frac{\|\Omega \odot (d_{t,i} - d_{s,i})\|_2}{\max(\|\Omega \odot d_{t,i}\|_2,\, 10^{-12})}\right), \\
    \bar{P}_t &= P_{u_t} + (\gamma_i + g_i \Omega) \odot d_{t,i}.
\end{aligned}
\end{equation}

\paragraph{Adaptive source-residual correction.}
On local edits from step $k \ge 17$, let $\operatorname{pool}(\cdot)$ average squared values across RGB channels and $16 \times 16$ patches, $\operatorname{Up}_{16}(\cdot)$ denote bilinear $16\times$ upsampling, and $\tilde{M}_{\text{core}} = \operatorname{Up}_{16}(M_{\text{core}})$. Defining $m_i = \operatorname{pool}(\delta_i / t_i)$ and $u_i = \operatorname{pool}(x_{\text{src}} - \bar{P}_s)$, LoopEdit suppresses source feedback inside the core via
\begin{equation}
\begin{aligned}
    \beta_i &= \tilde{M}_{\text{core}} \odot \operatorname{Up}_{16}\!\left(\frac{m_i}{m_i + u_i + 0.08^2}\right), \\
    \Delta_i^{\text{corr}} &= (\bar{P}_t - \bar{P}_s) - \beta_i \odot (x_{\text{src}} - \bar{P}_s).
\end{aligned}
\label{eq:res_corr}
\end{equation}

\paragraph{Trajectory stabilization and cross-step noise schedules.}
On global edits over steps $9 \le k \le 24$, unconditional drift excess is damped before the Euler update, and on both branches cumulative displacement is contracted immediately after step $k = 8$:
\begin{equation}
\begin{aligned}
    \Delta_i^{\text{glob}} &= (\bar{P}_t - \bar{P}_s) - \tfrac{1}{2}\bigl((P_{u_t} - P_{u_s}) - \delta_i\bigr), \\
    \delta_8 &\leftarrow \tfrac{3}{8}\,\delta_8.
\end{aligned}
\end{equation}
Drawing independent noise $\eta_k \sim \mathcal{N}(0, \sigma_\varepsilon^2 I)$ ($\sigma_\varepsilon = 2.0$) and writing $\Omega_c = M_{\text{core}}^{\uparrow}$, local edits reuse the step-16 field inside $\Omega_c$ while drawing fresh noise outside, and global edits apply autoregressive correlation ($\rho = 0.85$, $\bar{\rho} = \sqrt{1 - \rho^2}$) before freezing at step 33:
\begin{align}
    \varepsilon_k^{\text{loc}} &=
    \begin{cases}
        \eta_k, & k \le 16, \\
        \Omega_c \odot \varepsilon_{16}^{\text{loc}} + (1 - \Omega_c) \odot \eta_k, & k \ge 17,
    \end{cases} \\
    \varepsilon_k^{\text{glob}} &=
    \begin{cases}
        \eta_k, & k \le 16, \\
        \rho\,\varepsilon_{k-1}^{\text{glob}} + \bar{\rho}\,\eta_k, & 17 \le k \le 33, \\
        \varepsilon_{33}^{\text{glob}}, & k \ge 34.
    \end{cases}
\end{align}

\subsection{System, schedule, and protocol reference tables}

\begin{table*}[t]
    \centering
    \footnotesize
    \setlength{\tabcolsep}{6pt}
    \begin{tabular}{@{}p{4.3cm}p{12.1cm}@{}}
        \toprule
        Component & Exact Specification \tabularnewline
        \midrule
        \multicolumn{2}{@{}l}{\textit{Frozen Backbone \& Precision}} \tabularnewline
        \raggedright Backbone \& text encoder & \raggedright Frozen pixel-space Looped-DiT B/16 (258M denoiser params) + frozen FLAN-T5-Large (599M total) \tabularnewline
        \raggedright Input preprocessing & \raggedright Center-cropped, bicubic-resized to $512 \times 512$ RGB normalized to $[-1, 1]^{512 \times 512 \times 3}$ \tabularnewline
        \raggedright Patch grid \& block split & \raggedright $16 \times 16$ patches on $h \times w = 32 \times 32$ grid ($L = 1024$ tokens), width $D = 768$, $(6, 5, 6)$ split across $A, B, C$ \tabularnewline
        \raggedright Recurrent core $B$ & \raggedright $K = 4$ weight-shared loops, 12 attention heads, Exclusive Self-Attention, no timestep conditioning \tabularnewline
        \raggedright Numerical precision & \raggedright \texttt{bfloat16} autocast with TF32 enabled; \texttt{float32} Euler accumulation and evidence ranking \tabularnewline
        \midrule
        \multicolumn{2}{@{}l}{\textit{Pre-Sampling Probe \& Spatial Supports}} \tabularnewline
        \raggedright Probe forward pass & \raggedright One unanchored batch-12 forward per request over $T = \{0.1, 0.2, 0.3, 0.5, 0.7, 0.9\}$; fixed seed $777$, $\sigma_\varepsilon = 2.0$ \tabularnewline
        \raggedright Scope gate \& diff tokens & \raggedright $\mathrm{CV}(S_1)$ at $t_p = 0.5$ vs.\ $\tau_{\text{cv}} = 0.3$; token-level diff opcodes extract changed words $(I_s, I_t)$ \tabularnewline
        \raggedright Core \& anchoring regions & \raggedright Strict 256-bin Otsu ($>$) on Eq.~\eqref{eq:fusion_score} at $t_p = 0.5$; remove 8-conn.\ components $<4$ tokens; 8-conn.\ fill $\to M_{\text{core}}$; $3 \times 3$ dilation $\to M$ \tabularnewline
        \raggedright Continuous evidence $q$ & \raggedright Mean fused score over $t \in \{0.3, 0.5, 0.7\}$, Gaussian smooth ($\sigma = 1.0$), normalized mid-rank on $M$, bilinear to $512 \times 512$ \tabularnewline
        \midrule
        \multicolumn{2}{@{}l}{\textit{PIE-Bench Evaluation \& Timing Protocol}} \tabularnewline
        \raggedright PIE-Bench averaging & \raggedright 700 prompts across 10 categories; seeds $0, 1, 2$ averaged per prompt before uniform prompt mean (2,100 runs) \tabularnewline
        \raggedright Evaluation subsets & \raggedright 556 prompts (1,668 runs) with non-empty BG masks (144 full-image); 515 local prompts for Region IoU \tabularnewline
        \raggedright Scope-gate split & \raggedright 576 local-routed and 124 global-routed prompts (frozen across all ablations) \tabularnewline
        \raggedright RTX PRO 6000 benchmark & \raggedright Idle NVIDIA RTX PRO 6000 Blackwell Server Edition; 3 warm-up + 20 timed requests (seed 0, 15 non-empty BG); median latency + \texttt{FlopCounterMode} TFLOPs; excludes model load, disk write, and scoring \tabularnewline
        \bottomrule
    \end{tabular}
    \caption{Backbone architecture, pre-sampling probe, spatial region construction, and evaluation/timing protocol specifications.}
    \label{tab:impl_spec}

    \bigskip

    \setlength{\tabcolsep}{6pt}
    \begin{tabular}{@{}p{4.3cm}p{6.0cm}p{5.8cm}@{}}
        \toprule
        Mechanism / Hyperparameter & Local Branch ($\mathrm{CV}(S_1) \ge 0.3$, 576 prompts) & Global Branch ($\mathrm{CV}(S_1) < 0.3$, 124 prompts) \tabularnewline
        \midrule
        \raggedright Zero-change shortcut & \multicolumn{2}{p{12.2cm}@{}}{\raggedright If $I_s = \varnothing$ and $I_t = \varnothing$ (identity route), return $x_{\text{edit}} = x_{\text{src}}$ directly before sampling} \tabularnewline
        \raggedright Parallel step lanes & \multicolumn{2}{p{12.2cm}@{}}{\raggedright 4-lane batch $(u_s, s, u_t, t)$ with image inputs $[z_{s,i}, z_{s,i}, z_{t,i}, z_{t,i}]$ and text $[\varnothing, c_s, \varnothing, c_t]$} \tabularnewline
        \raggedright Schedule start \& floor & \raggedright $t_{\text{start}}^{\text{loc}} = 0.05$, $N = 50$ uniform steps, $\epsilon_t = 0.05$, $\sigma_\varepsilon = 2.0$ & \raggedright $t_{\text{start}}^{\text{glob}} = 0.10$, $N = 50$ uniform steps, $\epsilon_t = 0.05$, $\sigma_\varepsilon = 2.0$ \tabularnewline
        \raggedright Intra-loop writeback Eq.~\eqref{eq:anchor} & \raggedright Reset target image tokens outside $M$ after $r = 1, \dots, 4$ & \raggedright Disabled (full canvas evolves freely) \tabularnewline
        \raggedright Base CFG \& late damping & \raggedright $\gamma = 6.0$; symmetric damping to $3.0$ for $t_i > t_{\text{late}} = 0.9$ & \raggedright $\gamma = 6.0$ constant across all 50 steps \tabularnewline
        \raggedright Difference-gated gain & \raggedright $9 \le k \le 37$: $g_{\max} = 8.0$ over active core $M_{\text{core}}^{\uparrow}$ & \raggedright $9 \le k \le 37$: $g_{\max} = 4.0$ over full canvas \tabularnewline
        \raggedright Source-residual correction & \raggedright $k \ge 17$: Eq.~\eqref{eq:res_corr} inside $\tilde{M}_{\text{core}}$ ($0.08^2$ floor, $16\times 16$ pool) & \raggedright Disabled \tabularnewline
        \raggedright Displacement contraction & \raggedright Immediately after step $k = 8$: $\delta_8 \leftarrow 0.375\,\delta_8$ & \raggedright Immediately after step $k = 8$: $\delta_8 \leftarrow 0.375\,\delta_8$ \tabularnewline
        \raggedright Unconditional drift damping & \raggedright Disabled & \raggedright $9 \le k \le 24$: subtract $\tfrac{1}{2}((P_{u_t} - P_{u_s}) - \delta_i)$ \tabularnewline
        \raggedright Cross-step noise & \raggedright $k \le 16$ fresh; $k \ge 17$ freeze $\varepsilon_{16}$ inside $M_{\text{core}}^{\uparrow}$, fresh outside & \raggedright $k \le 16$ fresh; $17 \le k \le 33$ AR $0.85$; $k \ge 34$ freeze $\varepsilon_{33}$ \tabularnewline
        \raggedright Output fusion & \raggedright Smoothstep $\alpha(q) \in [0.51, 1.0]$ on 8-bit RGB $I_{\text{src}}, I_{\text{raw}}$ & \raggedright Quantize $x_{\text{src}} + \delta_{50}$ to 8-bit RGB directly \tabularnewline
        \raggedright $N \times K$ boundary scaling & \multicolumn{2}{p{12.2cm}@{}}{\raggedright Probe stays at $K = 4$; 50-step boundaries $\{8, 16, 24, 33, 37\}$ map proportionally to $N$ (half-steps up)} \tabularnewline
        \bottomrule
    \end{tabular}
    \caption{Branch-routing logic and 50-step trajectory control schedule ($k = 1, \dots, 50$ corresponding to step index $i = k - 1$).}
    \label{tab:schedule_spec}
\end{table*}

Tables~\ref{tab:impl_spec} and~\ref{tab:schedule_spec} summarize the frozen backbone specifications, pre-sampling probe settings, evaluation and timing protocols, and branch-specific 50-step trajectory schedules.

\section{Extended Baseline Comparison}
\label{app:ext_quant}

\begin{table*}[t]
    \centering
    \footnotesize
    \renewcommand{\arraystretch}{0.96}
    \setlength{\tabcolsep}{3.0pt}
    \begin{tabular}{@{}llccccccccc@{}}
        \toprule
        & & & & \multicolumn{1}{c}{Structure} & \multicolumn{4}{c}{Background preservation} & \multicolumn{2}{c}{CLIP similarity} \\
        \cmidrule(lr){5-5}\cmidrule(lr){6-9}\cmidrule(lr){10-11}
        Method & Model (Params) & Inv.-free & No ext. & Distance $\downarrow$ & PSNR $\uparrow$ & LPIPS $\downarrow$ & MSE $\downarrow$ & SSIM $\uparrow$ & Whole $\uparrow$ & Edited $\uparrow$ \\
        \midrule
        Edit-Friendly DDPM~\cite{huberman2024editfriendly} & SD1.4 (860M) & $\times$ & $\checkmark$ & -- & 24.55 & 91.88 & 95.58 & 81.57 & 23.97 & 21.03 \\
        InfEdit~\cite{xu2024infedit} & LCM/SD1.5 (860M) & $\checkmark$ & $\checkmark$ & 13.78 & 28.51 & 47.58 & 32.09 & 85.66 & 25.03 & 22.22 \\
        RF-Inversion~\cite{rout2025rfinversion} & FLUX.1-dev (12B) & $\times$ & $\checkmark$ & 64.61 & 17.97 & 242.00 & 221.24 & 64.92 & 25.29 & 22.91 \\
        FTEdit~\cite{xu2025ftedit} & SD3.5 Large (8.1B) & $\times$ & $\checkmark$ & 18.17 & 26.62 & 80.55 & 40.24 & 91.50 & 25.74 & 22.27 \\
        Stable Flow~\cite{avrahami2025stableflow} & FLUX.1-dev (12B) & $\times$ & $\checkmark$ & 19.25 & 23.04 & 77.09 & 84.78 & 87.22 & 24.06 & 21.18 \\
        RF-Edit~\cite{wang2025rfsolver} & FLUX.1-dev (12B) & $\times$ & $\checkmark$ & 24.45 & 24.41 & 113.44 & 56.46 & 83.84 & 25.03 & 22.28 \\
        FireFlow~\cite{deng2025fireflow} & FLUX.1-dev (12B) & $\times$ & $\checkmark$ & 27.27 & 23.08 & 128.65 & 71.11 & 81.25 & 25.34 & 22.92 \\
        InstantEdit (12-step)~\cite{gong2025instantedit} & PeRFlow/SD1.5 (860M) & $\checkmark$ & $\checkmark$ & 12.57 & 29.63 & 35.27 & 24.57 & 87.40 & 26.06 & 22.73 \\
        ReFlex ($k{=}20, m{=}T$)~\cite{kim2025reflex} & FLUX.1-dev (12B) & $\times$ & $\checkmark$ & 35.42 & 28.05 & 57.87 & 57.30 & 92.08 & 26.30 & 23.05 \\
        FlowEdit~\cite{kulikov2025flowedit} & SD3 Medium (2B) & $\checkmark$ & $\checkmark$ & 27.24 & 22.13 & 105.46 & 87.34 & 83.48 & 26.83 & 23.67 \\
        FlowEdit~\cite{kulikov2025flowedit} & FLUX.1-dev (12B) & $\checkmark$ & $\checkmark$ & 27.61 & 22.23 & 111.32 & 90.98 & 83.64 & 25.39 & 22.62 \\
        DNAEdit~\cite{xie2025dnaedit} & SD3.5 Medium (2.5B) & $\checkmark$ & $\checkmark$ & 14.19 & 26.66 & 74.57 & 32.76 & 88.63 & 25.63 & 22.71 \\
        SplitFlow~\cite{yoon2025splitflow} & SD3.5 (2.5B/8.1B) & $\checkmark$ & $\checkmark$ & \underline{11.68} & 27.12 & 52.93 & 30.61 & 89.76 & 26.29 & 22.89 \\
        FlowAlign~\cite{kim2026flowalign} & SD3.5 Medium (2.5B) & $\checkmark$ & $\checkmark$ & 33.49 & 24.06 & 68.91 & 54.29 & 86.33 & 25.64 & 22.40 \\
        UniEdit-Flow ($\alpha{=}0.6$)~\cite{jiao2026unieditflow} & FLUX (12B) & $\times$ & $\checkmark$ & \textbf{10.14} & 29.54 & 64.77 & 18.30 & 90.42 & 25.80 & 22.33 \\
        DRFS~\cite{beaudouin2026dvrf} & SD3.5 (2.5B/8.1B) & $\checkmark$ & $\checkmark$ & 12.00 & 26.97 & 55.83 & 30.76 & 89.41 & 26.45 & 23.17 \\
        DirectEdit (w/o mask)~\cite{yang2026directedit} & FLUX.1-dev (12B) & $\times$ & $\checkmark$ & 21.93 & 24.70 & 102.92 & 56.76 & 85.76 & 25.89 & 22.74 \\
        DirectEdit$^\dagger$ (Qwen3-VL+SAM)~\cite{yang2026directedit} & FLUX.1-dev (12B) & $\times$ & $\times$ & 17.94 & 32.63 & 35.45 & 25.05 & 93.49 & 25.39 & 22.45 \\
        WSSC~\cite{tang2026wssc} & FLUX.1-dev (12B) & $\checkmark$ & $\checkmark$ & 30.95 & 26.17 & 54.02 & 39.24 & 90.60 & 25.52 & 23.05 \\
        \midrule
        LoopEdit (ours, $20\times 2$) & Looped-DiT B/16 (258M) & $\checkmark$ & $\checkmark$ & 16.77 & \underline{34.73} & \underline{28.69} & \underline{12.40} & \underline{96.90} & \textbf{27.14} & \textbf{23.89} \\
        LoopEdit (ours, $50\times 4$) & Looped-DiT B/16 (258M) & $\checkmark$ & $\checkmark$ & 13.20 & \textbf{36.63} & \textbf{22.19} & \textbf{8.69} & \textbf{97.65} & \underline{26.98} & \underline{23.81} \\
        \bottomrule
    \end{tabular}
    \caption{Extended quantitative comparison on PIE-Bench (700 prompts) across 17 published baselines (19 rows) on all seven standard metrics, using the same scales as Tab.~\ref{tab:main_quant} (Structure Distance and LPIPS $\times 10^3$, MSE $\times 10^4$, SSIM $\times 10^2$; ``--'' denotes not reported in the source table). Bold: best; underline: second best; $^\dagger$DirectEdit uses external Qwen3-VL and SAM segmentation.}
    \label{tab:ext_quant}
\end{table*}

Table~\ref{tab:ext_quant} expands Tab.~\ref{tab:main_quant} to all 17 published diffusion and rectified-flow baselines (19 baseline rows) compiled from published PIE-Bench evaluations, adding UNet-based editors~\cite{huberman2024editfriendly, xu2024infedit} alongside further SD3.5 and FLUX editors~\cite{xu2025ftedit, kim2025reflex, kulikov2025flowedit, xie2025dnaedit, yoon2025splitflow, kim2026flowalign, yang2026directedit}. Across both UNet and 2B to 12B flow paradigms, inversion-based editors anchor trajectories closely to the source at the expense of target alignment or background drift, while step-only inversion-free transport trades background preservation for semantic change. Both LoopEdit schedules surpass all 17 compared baselines on all four background preservation metrics and both CLIP similarity metrics while staying competitive on structure distance.

\section{Extended Quantitative and Visual Ablations}
\label{app:ablations}

\subsection{Quantitative component and generation ablations}

\begin{table*}[t]
    \centering
    \footnotesize
    \setlength{\tabcolsep}{4pt}
    \begin{tabular}{@{}p{4.3cm}p{2.2cm}p{1.4cm}p{1.1cm}p{3.8cm}p{2.5cm}@{}}
        \toprule
        Variant (Table / Figure Label) & Localization & Writeback & Fusion & Core / Trajectory Controls & Sampling Accounting \tabularnewline
        \midrule
        \multicolumn{6}{@{}l}{\textit{Main \& fine-grained spatial-protection ablations (Tabs.~\ref{tab:ablation}, \ref{tab:ablation_fine}; Fig.~\ref{fig:ablation_ext})}} \tabularnewline
        \raggedright w/o Intrinsic scope localization (\emph{$S_1$ only}) & \raggedright $S_1$ only (no attn.) & 1, 2, 3, 4 & $\checkmark$ & \raggedright Full ARC core \& trajectory & \raggedright 1,728 local + 372 Full \tabularnewline
        \raggedright w/o Subspace residual projection & \raggedright Standard (gate on) & None & $\times$ & \raggedright Full ARC core \& trajectory & \raggedright 2,100 fresh runs \tabularnewline
        \raggedright w/o writeback (fusion only) & Standard & None & $\checkmark$ & \raggedright Full ARC core \& trajectory & \raggedright 2,100 fresh runs \tabularnewline
        \raggedright w/o output fusion & Standard & 1, 2, 3, 4 & $\times$ & \raggedright Full ARC core \& trajectory & \raggedright 2,100 fresh runs \tabularnewline
        \raggedright Last-loop projection only (\emph{Last-loop only}) & Standard & 4 & $\checkmark$ & \raggedright Full ARC core \& trajectory & \raggedright 1,728 local + 372 Full \tabularnewline
        \raggedright Every-other-loop projection & Standard & 2, 4 & $\checkmark$ & \raggedright Full ARC core \& trajectory & \raggedright 1,728 local + 372 Full \tabularnewline
        \raggedright w/o Damped trajectory contraction (\emph{w/o late damping}) & Standard & 1, 2, 3, 4 & $\checkmark$ & \raggedright Hold $\gamma_i = 6.0$ at $t_i > 0.9$ & \raggedright 1,728 local + 372 Full \tabularnewline
        \raggedright Target-only late damping (\emph{Target-only damping}) & Standard & 1, 2, 3, 4 & $\checkmark$ & \raggedright Damp target only ($6.0 \to 3.0$) & \raggedright 1,728 local + 372 Full \tabularnewline
        \midrule
        \multicolumn{6}{@{}l}{\textit{Core generation-control ablations (Tab.~\ref{tab:ablation_gen}; Fig.~\ref{fig:ablation_ext})}} \tabularnewline
        \raggedright w/o residual corr.\ \& noise reuse (\emph{w/o corr.\ \& reuse}) & Standard & 1, 2, 3, 4 & $\checkmark$ & \raggedright No corr., fresh noise every step & \raggedright 2,100 fresh runs \tabularnewline
        \raggedright w/o core noise reuse & Standard & 1, 2, 3, 4 & $\checkmark$ & \raggedright Residual corr.\ on, fresh noise & \raggedright 2,100 fresh runs \tabularnewline
        \raggedright w/o residual correction & Standard & 1, 2, 3, 4 & $\checkmark$ & \raggedright No corr., core noise reuse on & \raggedright 2,100 fresh runs \tabularnewline
        \midrule
        \multicolumn{6}{@{}l}{\textit{Visual-only global-branch controls (Fig.~\ref{fig:ablation_ext}c)}} \tabularnewline
        \raggedright Always local & \raggedright Bypass scope gate & 1, 2, 3, 4 & $\checkmark$ & \raggedright Force all prompts onto local & \raggedright Visual panel only \tabularnewline
        \raggedright w/o drift damping & Standard & 1, 2, 3, 4 & $\checkmark$ & \raggedright Omit global uncond.\ damping & \raggedright Visual panel only \tabularnewline
        \raggedright Fresh global noise & Standard & 1, 2, 3, 4 & $\checkmark$ & \raggedright Fresh noise on global ($k \ge 17$) & \raggedright Visual panel only \tabularnewline
        \midrule
        Full (ours) & Standard & 1, 2, 3, 4 & $\checkmark$ & \raggedright Full ARC core \& trajectory & \raggedright 2,100 fresh runs \tabularnewline
        \bottomrule
    \end{tabular}
    \caption{Complete specification and sample accounting of ablation variants across Tab.~\ref{tab:ablation}, Tabs.~\ref{tab:ablation_fine} and~\ref{tab:ablation_gen}, and Fig.~\ref{fig:ablation_ext}. All configurations share the frozen seed-0 probe and scope-gate routing (576 local and 124 global prompts); local-only switches reuse the 372 unaffected global runs from Full.}
    \label{tab:ablation_defs}
\end{table*}

\begin{table*}[t]
    \centering
    \footnotesize
    \setlength{\tabcolsep}{6pt}
    \begin{tabular}{@{}lccccccccc@{}}
        \toprule
        & Writeback & Output & Struct. & \multicolumn{4}{c}{Background preservation} & \multicolumn{2}{c}{CLIP similarity} \\
        \cmidrule(lr){4-4}\cmidrule(lr){5-8}\cmidrule(lr){9-10}
        Variant & Loops & Fusion & Dist. $\downarrow$ & PSNR $\uparrow$ & LPIPS $\downarrow$ & MSE $\downarrow$ & SSIM $\uparrow$ & Whole $\uparrow$ & Edited $\uparrow$ \\
        \midrule
        w/o writeback (fusion only) & -- & $\checkmark$ & 17.14 & 29.77 & 40.32 & 16.23 & 95.77 & \textbf{27.14} & \underline{23.90} \\
        w/o output fusion & 1, 2, 3, 4 & $\times$ & 15.35 & 34.58 & 27.35 & 11.68 & 97.08 & \textbf{27.14} & \textbf{24.00} \\
        Last-loop projection only & 4 & $\checkmark$ & 13.55 & 36.25 & 23.16 & 9.12 & 97.57 & 26.99 & 23.77 \\
        Every-other-loop projection & 2, 4 & $\checkmark$ & 13.38 & \underline{36.50} & \underline{22.71} & 8.86 & \underline{97.61} & 26.98 & 23.78 \\
        Target-only late damping & 1, 2, 3, 4 & $\checkmark$ & \underline{13.24} & 36.09 & 23.78 & \underline{8.75} & 97.51 & 26.96 & 23.80 \\
        \midrule
        Full (ours) & 1, 2, 3, 4 & $\checkmark$ & \textbf{13.20} & \textbf{36.63} & \textbf{22.19} & \textbf{8.69} & \textbf{97.65} & 26.98 & 23.81 \\
        \bottomrule
    \end{tabular}
    \caption{Fine-grained component ablation on PIE-Bench (700 prompts, 3 seeds; same metric scales as Tab.~\ref{tab:main_quant}) separating per-loop writeback, output fusion, writeback schedule at fixed $K = 4$, and late-damping symmetry. Bold: best; underline: second best within the group. The 124 global prompts share identical outputs across all rows.}
    \label{tab:ablation_fine}

    \bigskip

    \setlength{\tabcolsep}{7pt}
    \begin{tabular}{@{}lccccccccc@{}}
        \toprule
        & Residual & Core Noise & Struct. & \multicolumn{4}{c}{Background preservation} & \multicolumn{2}{c}{CLIP similarity} \\
        \cmidrule(lr){4-4}\cmidrule(lr){5-8}\cmidrule(lr){9-10}
        Variant & Corr. & Reuse & Dist. $\downarrow$ & PSNR $\uparrow$ & LPIPS $\downarrow$ & MSE $\downarrow$ & SSIM $\uparrow$ & Whole $\uparrow$ & Edited $\uparrow$ \\
        \midrule
        w/o residual corr.\ \& noise reuse & $\times$ & $\times$ & \textbf{10.63} & \textbf{37.96} & \textbf{15.84} & \textbf{6.52} & \textbf{98.42} & 26.48 & 23.18 \\
        w/o core noise reuse & $\checkmark$ & $\times$ & \underline{11.92} & \underline{37.66} & \underline{18.96} & \underline{7.04} & \underline{98.11} & 26.69 & 23.30 \\
        w/o residual correction & $\times$ & $\checkmark$ & 12.17 & 36.99 & 19.42 & 7.82 & 98.00 & \underline{26.77} & \underline{23.55} \\
        \midrule
        Full (ours) & $\checkmark$ & $\checkmark$ & 13.20 & 36.63 & 22.19 & 8.69 & 97.65 & \textbf{26.98} & \textbf{23.81} \\
        \bottomrule
    \end{tabular}
    \caption{Core generation-control ablation on PIE-Bench (700 prompts, 3 seeds; same metric scales as Tab.~\ref{tab:main_quant}) with per-loop writeback and continuous output fusion fixed. Bold: best; underline: second best within the group. The 124 global prompts share identical outputs across all four rows.}
    \label{tab:ablation_gen}
\end{table*}

Table~\ref{tab:ablation_defs} documents every ablation variant appearing in Tab.~\ref{tab:ablation}, Tabs.~\ref{tab:ablation_fine} and~\ref{tab:ablation_gen}, and Fig.~\ref{fig:ablation_ext}, along with its exact sampling accounting. Table~\ref{tab:ablation_fine} separates per-loop writeback, continuous output fusion, writeback loop schedule, and late-damping symmetry. All three writeback schedules execute $K = 4$ passes per step and reset off-region tokens after Loop 4, while adding earlier resets at Loop 2 and Loops 1, 3 progressively improves structure distance and all four background metrics. Table~\ref{tab:ablation_gen} evaluates core source-residual correction and core noise reuse with spatial protection fixed: enabling both raises local Edited CLIP by $+0.767$ (95\% CI $[0.639, 0.902]$ over the 576 local prompts), trading a controlled drop in structure and background scores for cleaner removal and texture synthesis that lift LoopEdit above all compared baselines on CLIP alignment.

\subsection{Multi-group visual ablations}

\begin{figure*}[t]
    \centering
    \includegraphics[width=\textwidth]{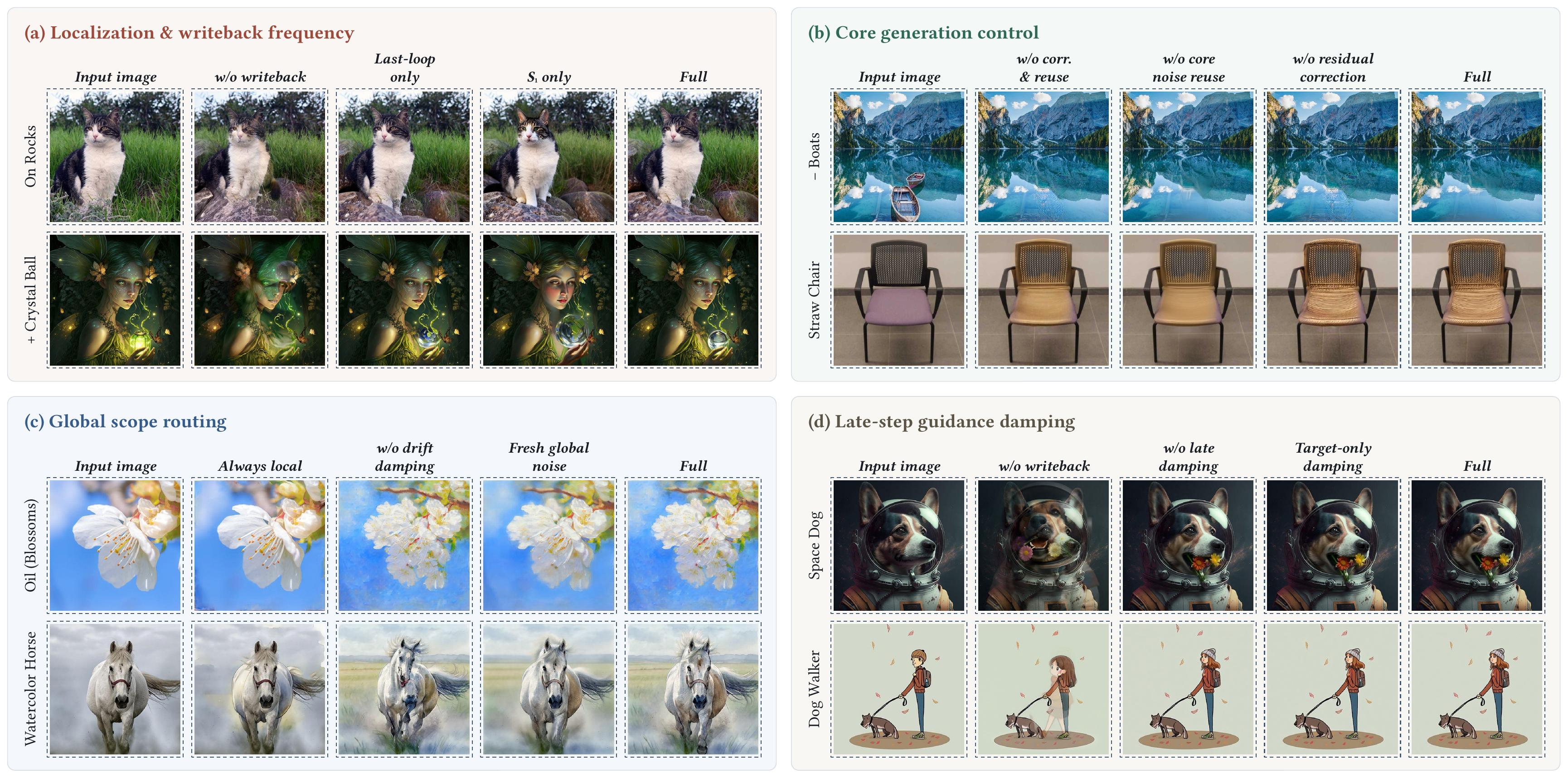}
    \caption{\textbf{Extended multi-group visual ablation on eight PIE-Bench prompts.} \textbf{(a)} Localization and writeback frequency; \textbf{(b)} core generation control; \textbf{(c)} global scope routing; and \textbf{(d)} late-step guidance damping. Each two-row panel compares its ablated variants against Full.}
    \label{fig:ablation_ext}
\end{figure*}

Figure~\ref{fig:ablation_ext} extends Fig.~\ref{fig:ablation} to eight additional PIE-Bench prompts organized into four mechanism groups. In (a), disabling writeback or omitting changed-word attention alters subject identity and pose, while resetting only at Loop 4 softens edit boundaries. In (b), omitting source-residual correction leaves faint boat hulls or noisy chair weave, and disabling core noise reuse blurs water reflections and flattens the woven straw seat. In (c), forcing local routing suppresses full-canvas stylization, omitting global drift damping shifts scene layout and pose, and drawing fresh global noise weakens brushstroke coherence. In (d), removing writeback alters the dog's breed and duplicates background figures, while omitting or breaking symmetry in late-step guidance damping introduces subtle late-step background and color shifts quantified in Tabs.~\ref{tab:ablation} and~\ref{tab:ablation_fine}.

\section{Efficiency, Memory, and Test-Time Scaling}
\label{app:efficiency}

\begin{table*}[t]
    \centering
    \footnotesize
    \setlength{\tabcolsep}{3.5pt}
    \begin{tabular}{@{}llccccccc@{}}
        \toprule
        & & \multicolumn{5}{c}{Efficiency} & \multicolumn{2}{c}{20-Image Subset Quality} \\
        \cmidrule(lr){3-7}\cmidrule(lr){8-9}
        Method & Model (Params) & Latency (s) $\downarrow$ & [Q1, Q3] (s) & TFLOPs $\downarrow$ & Img.\ Fwd. & VRAM (GiB) $\downarrow$ & CLIP Ed.\ $\uparrow$ & BG LPIPS $\downarrow$ \\
        \midrule
        \multicolumn{9}{@{}l}{\textit{Baselines}} \\
        FlowEdit~\cite{kulikov2025flowedit} & SD3 Medium (2B) & 1.63 & [1.626, 1.630] & 291.8 & 132 & 17.2 & \textbf{26.58} & 92.2 \\
        FireFlow~\cite{deng2025fireflow} & FLUX.1-dev (12B) & 1.82 & [1.808, 1.837] & 400.4 & 18 & 32.5 & 24.36 & 128.1 \\
        RF-Inversion~\cite{rout2025rfinversion} & FLUX.1-dev (12B) & 5.34 & [5.335, 5.342] & 1217.5 & 56 & 32.0 & 24.71 & 201.4 \\
        RF-Edit~\cite{wang2025rfsolver} & FLUX.1-dev (12B) & 5.74 & [5.726, 5.747] & 1303.5 & 60 & 32.5 & 24.29 & 117.0 \\
        Stable Flow~\cite{avrahami2025stableflow} & FLUX.1-dev (12B) & 14.05 & [14.041, 14.047] & 3246.1 & 150 & 34.1 & 22.41 & 65.3 \\
        \midrule
        \multicolumn{9}{@{}l}{\textit{LoopEdit (ours)}} \\
        LoopEdit ($50 \times 4$, std.) & Looped-DiT B/16 (258M) & 1.89 & [1.888, 1.892] & 158.2 & 212 & \textbf{4.4} & \underline{26.27} & \textbf{19.6} \\
        LoopEdit ($50 \times 3$) & Looped-DiT B/16 (258M) & 1.63 & [1.627, 1.635] & 135.0 & 212 & \textbf{4.4} & 25.89 & 23.0 \\
        LoopEdit ($50 \times 2$) & Looped-DiT B/16 (258M) & 1.37 & [1.363, 1.367] & 111.8 & 212 & \textbf{4.4} & 25.47 & 26.8 \\
        LoopEdit ($25 \times 4$) & Looped-DiT B/16 (258M) & 1.04 & [1.040, 1.042] & 83.4 & 112 & \textbf{4.4} & 26.13 & \underline{19.9} \\
        LoopEdit ($25 \times 3$) & Looped-DiT B/16 (258M) & 0.91 & [0.904, 0.907] & 71.8 & 112 & \textbf{4.4} & 25.91 & 22.4 \\
        LoopEdit ($25 \times 2$) & Looped-DiT B/16 (258M) & \underline{0.82} & [0.808, 0.819] & \underline{60.2} & 112 & \textbf{4.4} & 26.14 & 26.2 \\
        LoopEdit ($20 \times 2$, fast) & Looped-DiT B/16 (258M) & \textbf{0.66} & [0.657, 0.662] & \textbf{49.9} & 92 & \textbf{4.4} & 26.02 & 26.9 \\
        \bottomrule
    \end{tabular}
    \caption{Runtime, compute, memory, and test-time step and loop scaling across $N \times K$ budgets on the 20-image NVIDIA RTX PRO 6000 Blackwell Server Edition benchmark ($512 \times 512$, seed 0; 15 images with non-empty background masks; BG LPIPS $\times 10^3$). [Q1, Q3] and Img.\ Fwd.\ are unranked dispersion and pass-count descriptors; bold: best and underline: second best in each ranked column. Subset quality scores are not directly comparable to full 700-prompt scores in Tab.~\ref{tab:main_quant}.}
    \label{tab:efficiency}

    \bigskip

    \setlength{\tabcolsep}{8pt}
    \begin{tabular}{@{}lcccc@{}}
        \toprule
        Metric & Prompts (Runs) & LoopEdit ($20 \times 2$) & LoopEdit ($50 \times 4$) & Paired $\Delta$ ($20\times 2 - 50\times 4$) [95\% CI] \\
        \midrule
        Structure Distance $\times 10^3 \downarrow$ & 700 (2,100) & 16.77 & 13.20 & $+3.575$ $[+3.134, +4.046]$ \\
        Background PSNR (dB) $\uparrow$ & 556 (1,668) & 34.73 & 36.63 & $-1.899$ $[-2.043, -1.757]$ \\
        Background LPIPS $\times 10^3 \downarrow$ & 556 (1,668) & 28.69 & 22.19 & $+6.496$ $[+5.661, +7.434]$ \\
        Background MSE $\times 10^4 \downarrow$ & 556 (1,668) & 12.40 & 8.69 & $+3.718$ $[+3.150, +4.327]$ \\
        Background SSIM $\times 10^2 \uparrow$ & 556 (1,668) & 96.90 & 97.65 & $-0.752$ $[-0.883, -0.637]$ \\
        CLIP Whole $\uparrow$ & 700 (2,100) & 27.14 & 26.98 & $+0.160$ $[+0.076, +0.246]$ \\
        CLIP Edited $\uparrow$ & 700 (2,100) & 23.89 & 23.81 & $+0.085$ $[-0.031, +0.196]$ \\
        \bottomrule
    \end{tabular}
    \caption{Full PIE-Bench paired comparison of LoopEdit ($20 \times 2$) minus LoopEdit ($50 \times 4$) over 3 seeds (2,000-resample source-image-clustered bootstrap 95\% CIs computed from unrounded per-prompt means).}
    \label{tab:fast_paired}
\end{table*}

Table~\ref{tab:efficiency} reports single-image latency, compute (TFLOPs), peak allocated GPU memory, and 20-image subset quality on one idle NVIDIA RTX PRO 6000 Blackwell Server Edition GPU (cross-session repeat of $50 \times 4$ measured $1.888\text{ s}$ against $1.890\text{ s}$, a $-0.15\%$ drift). In Fig.~\ref{fig:teaser} (bottom), compute per edit reports $20 \times 2$ from this benchmark ($49.9$ TFLOPs, $65.1\times$ below Stable Flow), while background LPIPS ($\times 10^3$) reports full 700-prompt PIE-Bench scores from Tab.~\ref{tab:main_quant} at $50 \times 4$ ($22.19$, $10.9\times$ below RF-Inversion). Across all seven $N \times K$ schedules, LoopEdit holds peak memory at $4.4\text{ GiB}$ ($4.393\text{ GiB}$, $25.5\%$ of FlowEdit's $17.2\text{ GiB}$), and scaling down to $20 \times 2$ ($0.66\text{ s}$, $49.9$ TFLOPs) outperforms all five timed baselines in latency, compute, and memory.

Table~\ref{tab:fast_paired} compares $20 \times 2$ directly against $50 \times 4$ across all 700 PIE-Bench prompts (3 seeds, 2,000-resample source-clustered bootstrap). On the full benchmark, $20 \times 2$ trails $50 \times 4$ on structure distance and all four background preservation metrics, while showing a small $+0.085$ Edited CLIP difference whose 95\% confidence interval ($[-0.031, +0.196]$) spans zero.

\end{document}